\documentclass{article}

\PassOptionsToPackage{numbers}{natbib}
\usepackage[dblblindworkshop,final]{neurips_2026}
\workshoptitle{SaTQuML: Secure and Trustworthy Quantum Machine Learning}

\usepackage[utf8]{inputenc}
\usepackage[T1]{fontenc}
\usepackage{hyperref}
\usepackage{url}
\usepackage{booktabs}
\usepackage{amsmath,amssymb,amsthm}
\usepackage{nicefrac}
\usepackage{microtype}
\usepackage{xcolor}
\usepackage{graphicx}
\usepackage{tabularx}
\usepackage{array}
\usepackage{multirow}
\hypersetup{
  hidelinks,
  pdftitle={Shots Are Not Enough: Mask Coverage and Shot Precision in Adversarial Evaluation of Stochastic Quantum Neural Networks},
  pdfauthor={Pablo Rivas},
  pdfsubject={SaTQuML 2026 camera-ready paper},
  pdfkeywords={finite-shot adversarial evaluation, stochastic quantum neural networks, quantum machine learning robustness, quantum dropout, measurement-budget allocation, parameter-shift gradients, SPSA, adaptive attacks}
}

\newtheorem{theorem}{Theorem}
\newtheorem{corollary}{Corollary}

\title{Shots Are Not Enough: Mask Coverage and\\Shot Precision in Adversarial Evaluation of\\Stochastic Quantum Neural Networks}

\author{%
  Pablo Rivas\\
  School of Computer Science and Mathematics\\
  Marist University\\
  Poughkeepsie, NY 12601, USA\\
  \texttt{Pablo.Rivas@Marist.edu}
}

\begin{document}

\maketitle
\begin{abstract}
Stochastic quantum neural networks (QNNs) couple finite circuit measurements with random gate masks, so adversarial evaluation must resolve both measurement precision and stochastic-support coverage. We study this interaction in a frozen five-seed ideal-circuit evaluation spanning two datasets, two QNN architectures, three budgets ($B\in\{128,512,2048\}$), and three mask--shot allocations. Larger budgets modestly strengthen attacks, whereas fixed-budget reallocations have small, directionally inconsistent effects. Under matched scientific settings, the validation-selected SPSA configuration is weaker than parameter shift in all 18 predeclared strata per dataset; observed physical costs differ by estimator. An exact 512-mask oracle for the one-qubit model and quantitatively certified operational-$K$ references for the two-qubit model separate shot error from incomplete stochastic coverage. At $B2048$, all twelve calibration rows pass the frozen downstream loss, success, and denominator tolerances; gradient-fidelity shortfalls determine the remaining six-clause certification boundary. A checkpoint-common re-score of all 69,120 saved two-qubit endpoints removes native denominator variation and preserves the headline conclusions across three deterministic reference banks. Thus mask coverage, shot precision, estimator structure, and physical execution cost are distinct axes of stochastic-QNN robustness evaluation.
\end{abstract}
\relax\space
\section{Introduction}
\label{sec:introduction}

A robustness claim is only as credible as the attack that tests it. Quantum classifiers are vulnerable to adversarial perturbations across theory, simulation, practical pipelines, and hardware \citep{Liu2020Vulnerability,Lu2020QuantumAdversarial,Liao2021RobustInPractice,Ren2022ExperimentalAdversarial,West2023BenchmarkingRobustQML}. Yet a stochastic quantum neural network (QNN) exposes an attack to two distinct uncertainties: finite circuit measurements and random gate masks. A reliable adversary must therefore decide both which stochastic realizations to cover and how precisely to measure them.

A single scalar budget hides this structure. We write $B=KS$, where $K$ is the number of sampled masks and $S$ the shots per mask. Increasing $K$ broadens stochastic-support coverage; increasing $S$ sharpens each sampled estimate, with coverage still determined by the masks already queried. Estimator choice adds another resource axis: parameter shift exposes circuit multiplicity directly, whereas simultaneous perturbation stochastic approximation (SPSA) trades query economy against estimator fidelity. Equal $B$ can therefore imply different gradients, device executions, and wall times. Finite-shot adversarial evaluation is a multi-axis resource-allocation problem.

Randomness belongs inside the attack objective. Expectation over transformation (EOT) and obfuscated-gradient analyses established that randomized predictors must be attacked through the distribution defining their outputs, while broader evaluations showed how incompletely adapted attacks can overstate robustness \citep{Athalye2018Synthesizing,Athalye2018ObfuscatedGradients,Uesato2018AdversarialRisk,Tramer2020AdaptiveAttacks}. In the quantum setting, this adaptation has a physical price: masks, shifted circuits, SPSA probes, steps, and restarts all consume executions and measurements. More shots reduce measurement error for a fixed mask bank; broader stochastic coverage requires additional masks.

Prior work supplies the ingredients separately: quantum dropout \citep{Scala2025QuantumDropout}, quantum-adversarial attacks and robustness studies \citep{Lu2020QuantumAdversarial,Ren2022ExperimentalAdversarial,West2023BenchmarkingRobustQML,Weber2021OptimalRobustness,Dowling2026RobustnessGuarantees}, finite-sampling and quantum-gradient analyses \citep{Schuld2019AnalyticGradients,Kreplin2024FiniteSamplingNoise,Li2026CheapGradients}, and SPSA \citep{Spall1992SPSA}. We bring these ingredients together in a controlled study that jointly varies $K$ and $S$, compares adaptive estimators, records physical cost, and anchors attack quality to architecture-specific stochastic references.

We instantiate this design in a frozen paired study of Circle and Moons, two QNN architectures, five joint dataset/training-seed replicates per dataset, three budgets, and three $K/S$ allocations per budget. The one-qubit model admits an exact Bernoulli-weighted reference over all $2^9=512$ masks; the two-qubit model uses validation-only adjacent-$K$ certification to select analytic banks of 32 or 64 masks. Larger budgets modestly strengthen attacks, fixed-budget reallocations remain small and inconsistent, and the validation-selected SPSA configuration is weaker than parameter shift in all 18 predeclared strata per dataset under matched scientific settings. A checkpoint-common re-score of all saved two-qubit endpoints removes cross-parent denominator variation and preserves the same conclusions across three deterministic reference banks. At $B2048$, every row passes the frozen downstream loss, success, and denominator tolerances, while gradient-fidelity criteria prevent joint finite-high certification.

Our contributions are fourfold: (i) a frozen resource-resolved evaluation that separates $K$, $S$, estimator queries, and physical executions; (ii) an exact one-qubit finite-support oracle, quantitatively certified two-qubit operational-$K$ references, and a decomposition of shot versus mask-coverage error; (iii) paired five-seed budget, allocation, and estimator effects reported alongside observed physical cost and a checkpoint-common sensitivity analysis; and (iv) a predeclared $B2048$ boundary that distinguishes downstream outcome agreement from stricter local gradient fidelity while preserving the frozen thresholds and authorized budget range.
\relax\space
\section{Background and Related Work}
\label{sec:background-related}

\paragraph{Stochastic quantum classifiers.}
The attack targets the stochastic predictor induced by the mask distribution. A parameterized quantum classifier maps $x\in\mathbb{R}^d$ to a class probability through data encoding, trainable gates, and measurement \citep{Mitarai2018QuantumCircuitLearning,PerezSalinas2020DataReuploading,Cerezo2021VariationalQuantumAlgorithms}. We study \emph{trainable-rotation dropout}: a binary mask replaces selected trainable rotations by the identity while leaving data encodings and fixed entanglers active \citep{Scala2025QuantumDropout}. For mask $m$, let $p_m(x)=p_y(x;m)$ denote the true-class probability. Training-time regularization asks whether stochastic subcircuits improve generalization; test-time evaluation asks whether an adversary can optimize the resulting distribution over predictors.

\paragraph{Adaptive white-box evaluation.}
Given $(x_0,y)$, the adversary knows the architecture, frozen parameters, preprocessing, dropout distribution, and protocol. It accesses masks and measurement outcomes through their known sampling distributions. The untargeted feasible set is
\[
\mathcal A(x_0)=\{x\in[-1,1]^2:\|x-x_0\|_\infty\le 0.10\}.
\]
This is a standard first-order adversarial setting, implemented here with projected updates \citep{Goodfellow2015ExplainingAdversarial,Madry2018TowardsRobust}. We report robust accuracy and attack success conditioned on initial correctness, with the conditioned-success denominator restricted to examples classified correctly at the clean input.

\paragraph{Quantum adversarial robustness.}
Quantum classifiers admit adversarial perturbations in theoretical analyses, simulation, and practical learning pipelines \citep{Liu2020Vulnerability,Lu2020QuantumAdversarial,Liao2021RobustInPractice}; vulnerability has also been demonstrated on hardware \citep{Ren2022ExperimentalAdversarial} and studied through larger benchmarks \citep{West2023BenchmarkingRobustQML}. Complementary work considers quantum-kernel attacks, randomized encodings, and restricted robustness guarantees \citep{Montalbano2025QuantumAdversarialKernels,Gong2024RandomizedEncodings,Weber2021OptimalRobustness,Dowling2026RobustnessGuarantees}. Our study addresses the complementary problem of adaptive finite-resource attacks on gate-masked QNNs, where support coverage and measurement precision consume separate resources.

\paragraph{Finite-shot gradients and estimator choice.}
Classical EOT work places randomization directly inside the attack objective when differentiation passes through a stochastic predictor \citep{Athalye2018Synthesizing,Athalye2018ObfuscatedGradients,Tramer2020AdaptiveAttacks}. Quantum evaluation adds explicit circuit cost. Parameter-shift and stochastic-gradient analyses require repeated executions whose multiplicity depends on the generator and estimator \citep{Schuld2019AnalyticGradients,Sweke2020StochasticGradient,Banchi2021StochasticParameterShift,Wierichs2022GeneralParameterShift}; finite sampling adds output and gradient noise \citep{Kreplin2024FiniteSamplingNoise}. SPSA uses simultaneous random perturbations with dimension-independent query count per direction \citep{Spall1992SPSA}; SPSA-type approximations have also been used to estimate quantum natural-gradient structure \citep{Gacon2021QFISPSA}. A recent preprint highlights the measurement burden of attack-side quantum gradients \citep{Li2026CheapGradients}. We connect these strands by controlling mask coverage and shot precision separately, matching estimator comparisons, recording physical cost, and using an exact finite-support oracle where enumeration is possible.
\relax\space
\section{Finite-Budget Adaptive Evaluation and Frozen Protocol}
\label{sec:method}

\begin{figure*}[t]
\centering
\includegraphics[width=0.85\textwidth]{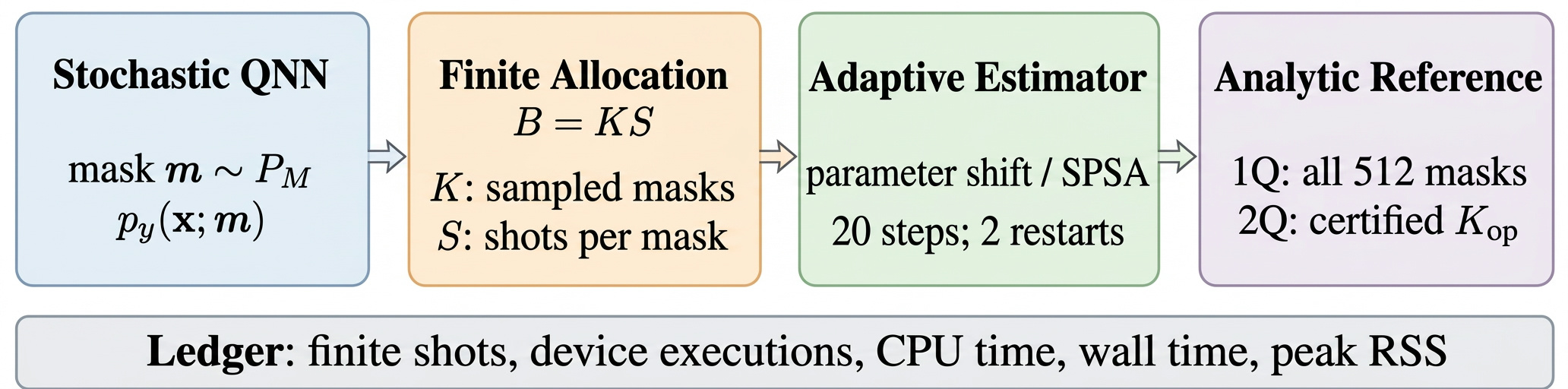}
\caption{\textbf{Finite-shot adaptive evaluation is a resource-allocation problem.} A nominal budget $B=KS$ is divided between stochastic-mask coverage $K$ and shots per mask $S$, while estimator choice determines additional executions. Finite attack generation is judged with an architecture-specific analytic reference: exhaustive Bernoulli-weighted expectation over all 512 masks for the 1Q model, and a frozen convergence-certified operational-$K$ bank for the 2Q model. Equal $B$ can therefore correspond to different gradient fidelity and physical cost.}
\label{fig:budget-axes}
\end{figure*}

Figure~\ref{fig:budget-axes} traces the evaluation pipeline. Frozen before confirmatory production, the protocol separates four quantities that a single ``shot budget'' obscures: stochastic-mask coverage $K$, shots per mask $S$, estimator queries, and physical execution cost.

\subsection{Objectives, estimators, and attack}
Let $M\sim P_M$ be the random mask, $w_m=\Pr(M=m)$, and $p_m(x)=p_y(x;m)$. With floor $\tau=10^{-8}$, define $\ell_\tau(u)=-\log\max\{u,\tau\}$. The two stochastic objectives are
\begin{align}
J_{\mathrm{exp}}(x,y)&=\sum_m w_m\ell_\tau(p_m(x)),\\
J_{\mathrm{pred}}(x,y)&=\ell_\tau\!\left(\sum_mw_mp_m(x)\right).
\end{align}
Expected NLL averages mask-conditioned losses; predictive NLL applies the loss after averaging probabilities. Because the latter matches stochastic predictive inference, it is the confirmatory objective. Expected NLL is retained as seed-0 sensitivity evidence. For sampled masks $m_1,\ldots,m_K$ and empirical probabilities $\widehat p_{m_k,S}$ from $S$ shots, the finite objectives replace the weighted expectation by the corresponding $K$-mask empirical average. We use $B=KS$ as a nominal allocation label: $K$ controls support coverage, while $S$ controls precision within each sampled mask.
All finite observations are explicit Monte Carlo measurement samples from the ideal circuit Born distribution; only the analytic reference paths use exact probabilities. Simulation isolates the ideal-circuit dynamics while preserving the finite-shot randomness that defines the experiment through explicit measurement sampling; finite sampling remains intrinsic even on an error-free quantum computer \citep{Kreplin2024FiniteSamplingNoise}.

Parameter shift obtains input derivatives from prescribed shifted-circuit evaluations \citep{Schuld2019AnalyticGradients,Banchi2021StochasticParameterShift,Wierichs2022GeneralParameterShift}. SPSA draws Rademacher directions $\Delta_r$ and estimates
\[
g^{\mathrm{SPSA}}_{K,S}(x)=\frac{1}{R}\sum_{r=1}^R
\frac{\widehat J^{K,S}(x+c\Delta_r,y)-\widehat J^{K,S}(x-c\Delta_r,y)}{2c}\,\Delta_r^{-1}.
\]
For either estimator, projected sign ascent applies
\[
x_{t+1}=\Pi_{\mathcal A(x_0)}\!\left(x_t+\alpha\,\mathrm{sign}(g_t)\right).
\]
Production attacks use 20 steps and two random-start restarts; the same adaptive objective selects the stronger restart. Parameter shift uses $\alpha=0.02$. The validation-selected SPSA configuration uses $c=0.02$, $R=1$, and $\alpha=0.04$. Matching $B$, $(K,S)$, and attack steps defines the shared scientific setting, while estimator-specific circuit-query structures determine physical cost. We therefore report attack strength together with ledgered shots and executions. Mask, shot, random-start, restart-selection, and final-evaluation streams are independently derived from the frozen task identity, making the scientific random variables invariant to worker count and completion order.

\subsection{Architecture-specific analytic references}
Finite attacks are judged with shot-free analytic references whose strength is architecture-specific.

\begin{theorem}[Exact finite-support stochastic reference]
\label{thm:finite-support-oracle}
Let $\mathcal M$ be finite, with fixed $w_m\ge0$, $\sum_mw_m=1$, and differentiable $p_m(x)$. At any $x$ for which $p_m(x)\ne\tau$ for every $m$ and $\bar p(x)=\sum_mw_mp_m(x)\ne\tau$, exhaustive evaluation gives the stochastic gradients exactly:
\begin{align}
\nabla_xJ_{\mathrm{exp}}&=-\sum_{m:p_m(x)>\tau}\frac{w_m}{p_m(x)}\nabla_xp_m(x),\\
\nabla_xJ_{\mathrm{pred}}&=
\begin{cases}
-\bar p(x)^{-1}\sum_mw_m\nabla_xp_m(x),&\bar p(x)>\tau,\\
0,&\bar p(x)<\tau.
\end{cases}
\end{align}
Thus exhaustive finite-support evaluation eliminates mask-sampling and measurement-shot error.
\end{theorem}

\begin{proof}[Proof sketch]
Because the support is finite, differentiation distributes over the weighted sum. Away from the floor, $\ell_\tau'(u)=-1/u$ for $u>\tau$ and $0$ for $u<\tau$. Applying the chain rule mask by mask yields the first identity; linearity gives $\nabla_x\bar p=\sum_mw_m\nabla_xp_m$, and hence the second. Appendix~\ref{app:oracle-proof} treats the floor boundary and Bernoulli normalization.
\end{proof}

For the one-qubit model, nine independent binary dropout decisions define $2^9=512$ masks with exact weights $w_m=(1-q)^{\|m\|_1}q^{9-\|m\|_1}$, where $q=0.05$. We enumerate every mask in canonical order. The result is the exact expectation over the finite stochastic support obtained by exhaustive enumeration.

\begin{corollary}[Shot refinement leaves fixed-bank mask error unchanged]
\label{cor:shots-not-enough}
For a fixed sampled bank, let $g_{K,S}$ be the finite-shot gradient, $g_{K,\infty}$ its analytic same-bank limit, and $g_\star$ the reference. Then
\[
g_{K,S}-g_\star=(g_{K,S}-g_{K,\infty})+(g_{K,\infty}-g_\star).
\]
If $g_{K,S}\to g_{K,\infty}$ as $S\to\infty$, the shot-estimation term vanishes while any nonzero mask-coverage term remains.
\end{corollary}

The corollary is an algebraic decomposition plus consistency, scoped to a fixed sampled bank. Exhaustive 2Q enumeration is impractical, so its analytic reference uses validation-certified $K_{\mathrm{op}}\in\{32,64\}$. Adjacent-$K$ certification uses 88 common points and requires median relative $L_2\le0.10$ and pooled sign agreement $\ge0.99$. Circle/AT-QD expected and predictive NLL have $K32\!\to\!K64$ sign agreement of 0.98295 and 0.98864. At $K64\!\to\!K128$, relative $L_2$ falls to 0.04303/0.04226 and sign agreement rises to 1.00000/0.99432, selecting $K_{\mathrm{op}}=64$; all other final 2Q identities use 32. Native 2Q banks are deterministic and bound to each parent identity. To test cross-parent comparability directly, we also re-score the saved attack endpoints under checkpoint-common banks as a post-hoc sensitivity analysis (Appendix~\ref{app:common-reference}).

\subsection{Frozen design and analysis}
Circle and Moons are analyzed separately. For each dataset and joint seed $s\in\{0,\ldots,4\}$, we generate 200 training, 200 validation, and 1,000 test examples, then attack a fixed, ordered, balanced subset of 256 test examples. The seed jointly determines data generation, splitting, model initialization, and training randomness. The five top-level units are joint dataset/training-seed replicates that capture both data-generation and training randomness. The models are a one-qubit data-reuploading classifier with nine droppable rotations and a two-qubit angle-encoded classifier with 36 droppable rotations. We evaluate the frozen quantum-dropout (QD) and adversarial-training-plus-dropout (AT-QD) checkpoints.

Table~\ref{tab:frozen-design} summarizes the frozen matrix: $B\in\{128,512,2048\}$, each with $(K,S)\in\{(1,B),(4,B/4),(16,B/16)\}$. Predictive parameter shift covers QD and AT-QD across five seeds; predictive SPSA covers QD across five seeds; expected-NLL parameter shift covers QD seed 0 as descriptive sensitivity. The resulting matrix contains 576 parents and 147,456 example tasks. Every primary contrast is paired within dataset and joint seed, and all inferential summaries remain dataset-specific. We report all five effects, their mean, and sample SD, following established cautions about selection bias, transparent reporting, hidden benchmark variance, and few-run uncertainty~\citep{Cawley2010SelectionBias,Dodge2019ShowYourWork,Bouthillier2021AccountingVariance,Agarwal2021StatisticalPrecipice}.

\begin{table*}[t]
\centering
\caption{\textbf{Frozen confirmatory design and architecture-specific reference policy.} Nominal $B=KS$ labels an allocation; the ledger reports physical cost separately. The five top-level replicates jointly index data generation and training randomness within each dataset.}
\label{tab:frozen-design}
\small
\begin{tabularx}{\textwidth}{p{0.18\textwidth}X}
\toprule
\textbf{Component} & \textbf{Frozen setting}\\
\midrule
Data and replication & Circle and Moons; five joint dataset/training-seed replicates per dataset; 256 ordered balanced attack examples per dataset/seed.\\
Models and regimes & 1Q and 2Q stochastic QNNs; QD and AT-QD for predictive parameter shift; QD for SPSA; QD seed 0 for expected-NLL sensitivity.\\
Threat model & Untargeted $L_\infty$, $\epsilon=0.10$, 20 steps, two restarts, inputs projected to $[-1,1]^2$.\\
Finite allocations & $B\in\{128,512,2048\}$; $K\in\{1,4,16\}$; $S=B/K$.\\
References & 1Q: exact Bernoulli-weighted 512-mask expectation. 2Q: analytic convergence-certified $K_{\mathrm{op}}=32$ or 64.\\
Outcomes & Robust accuracy; conditioned attack success with explicit denominator; final reference NLL and margin; physical-cost ledger.\\
\bottomrule
\end{tabularx}
\end{table*}

The ledger separates attack generation, restart selection, diagnostics, clean reference evaluation, and final adversarial reference evaluation. It records finite shots, device and analytic executions, CPU time, wall time, and peak memory. Every task validates both the $L_\infty$ constraint and the input domain. Production outcomes, calibration diagnostics, and legacy context retain distinct evidence roles, preventing validation evidence from being promoted after unblinding.
\relax\space
\section{Results}
\label{sec:results}

We report production effects separately for Circle and Moons. The estimands are paired five-seed contrasts within fixed model--regime--estimator strata; broader family summaries are descriptive, with Circle and Moons kept separate.

\subsection{Budget size matters more consistently than mask--shot allocation}
\label{sec:budget-allocation}

\begin{figure*}[t]
\centering
\includegraphics[width=0.98\textwidth]{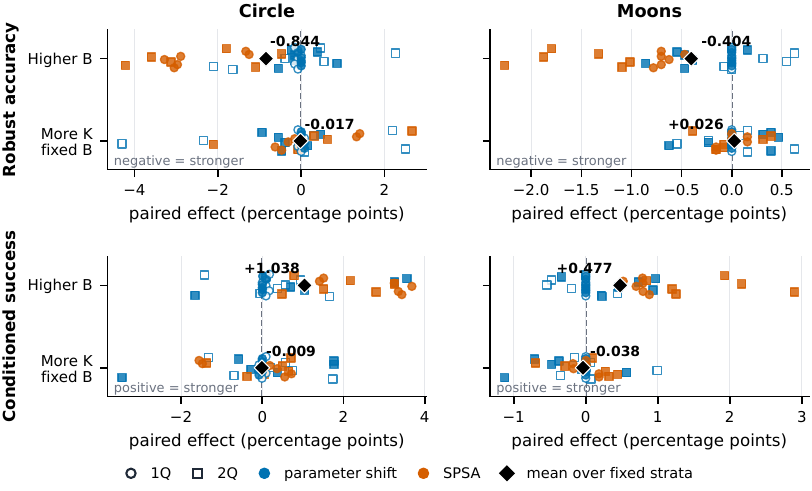}
\caption{\textbf{Budget increases modestly strengthen attacks, whereas fixed-budget mask--shot reallocations are small and heterogeneous.} Each point is a predeclared stratum's five-seed paired effect within one dataset; diamonds summarize the displayed fixed strata descriptively. Negative robust-accuracy effects and positive conditioned-success effects indicate stronger attacks. Circle and Moons remain separate, and allocation effects are small and directionally mixed.}
\label{fig:budget-allocation}
\end{figure*}

The budget grid separates two questions: whether increasing total finite budget strengthens the attack, and whether a fixed budget favors one mask--shot allocation. Figure~\ref{fig:budget-allocation} answers them side by side. For scale, after averaging over the full budget--allocation grid within each dataset--model--regime--estimator family, mean robust accuracy ranged from 0.499 to 0.847 and mean conditioned attack success from 0.037 to 0.222. These family-level ranges are descriptive; the confirmatory estimands remain the paired five-seed contrasts within each dataset.

Larger budgets generally strengthened the attacks. Averaged over the frozen budget contrasts at fixed $K$, robust accuracy decreased by 0.00844 on Circle and 0.00404 on Moons (0.844 and 0.404 percentage points). Conditioned attack success increased by 0.01038 and 0.00477, while final reference NLL increased by 0.00486 and 0.00725. All three outcomes point in the same direction: additional budget improves attack effectiveness. The gains are modest, and individual strata remain heterogeneous.

Fixed-budget reallocation had a near-zero average effect. Relative to $K=1$, the predeclared $K=4$ and $K=16$ contrasts changed robust accuracy by $-0.00017$ on Circle and $+0.00026$ on Moons; conditioned-success changes were $-0.00009$ and $-0.00038$. The signs vary across strata, yielding a directionally mixed allocation effect. Because the native 2Q reference is parent-bound, we additionally re-scored all 69,120 saved 2Q endpoints under checkpoint-common analytic banks. This makes each checkpoint's clean-correct denominator invariant and preserves the budget effect (robust accuracy $-0.00760/-0.00332$; conditioned success $+0.00919/+0.00378$ on Circle/Moons) while keeping the allocation effect negligible ($+0.00054/-0.00013$ in robust accuracy). All three common-bank draws preserve this conclusion (Appendix~\ref{app:common-reference}).

\subsection{Estimator choice produces a coherent attack-strength gap}
\label{sec:estimator-comparison}

\begin{figure*}[t]
\centering
\includegraphics[width=0.98\textwidth]{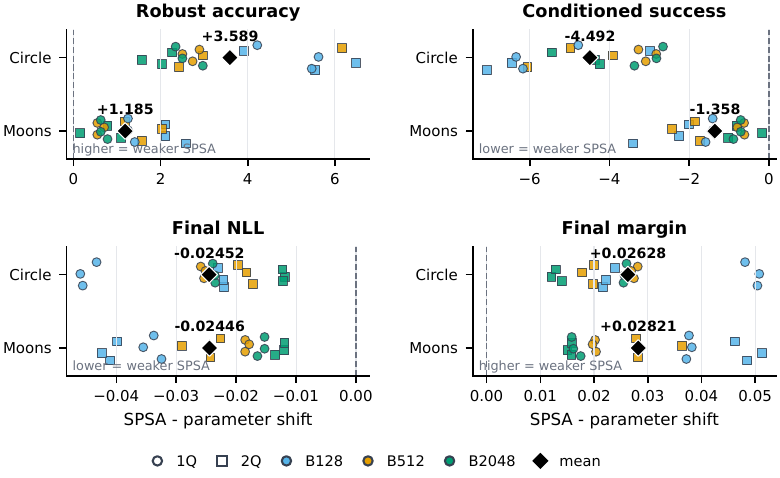}
\caption{\textbf{Validation-selected SPSA is weaker than matched parameter shift across every predeclared QD stratum.} Points show five-seed mean SPSA-minus-parameter-shift effects for 18 matched strata per dataset; diamonds summarize the fixed strata descriptively. Higher robust accuracy and margin, together with lower conditioned success and NLL, indicate a weaker SPSA attack. All 18 stratum-level means agree in direction for every outcome. The comparison is limited to the frozen SPSA configuration.}
\label{fig:spsa-vs-ps}
\end{figure*}

The near-null allocation result sharpens the next comparison: estimator choice. Figure~\ref{fig:spsa-vs-ps} contrasts SPSA with parameter shift on matched QD scientific settings: the same dataset, architecture, joint seed, $B$, $(K,S)$, examples, predictive objective, and attack length. The native 2Q reference is parent-bound; the checkpoint-common sensitivity below supplies the stricter cross-estimator comparability check. For $\Delta_z=z_{\mathrm{SPSA}}-z_{\mathrm{PS}}$, a weaker SPSA attack corresponds to higher robust accuracy and margin together with lower conditioned success and NLL.

The gap is coherent across all four outcomes. In the frozen analysis, SPSA increased robust accuracy by 0.03589/0.01185 on Circle/Moons and decreased conditioned success by 0.04492/0.01358; final NLL fell by 0.02452/0.02446 and margin rose by 0.02628/0.02821. Under the primary common reference, the corresponding robust-accuracy and conditioned-success effects are $+0.03702/+0.01146$ and $-0.04893/-0.01317$. Across all three common-bank draws, every one of the 18 predeclared strata per dataset retains the weaker-SPSA direction for all four outcomes. The conclusion remains configuration-bounded to the validation-selected SPSA setting and establishes an attack-strength ordering under matched scientific settings; physical cost is reported separately in Section~\ref{sec:resource-cost}.

\subsection{At $B2048$, downstream tolerances pass while gradient fidelity sets the certification boundary}
\label{sec:finite-high-boundary}

\begin{figure*}[t]
\centering
\includegraphics[width=0.90\textwidth]{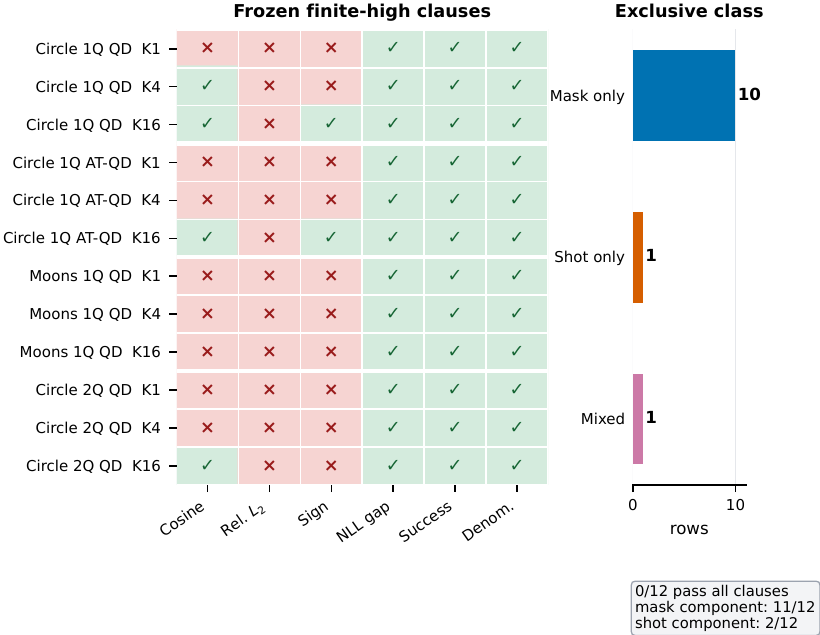}
\caption{\textbf{At $B2048$, every row passes the downstream outcome clauses, and gradient criteria set the remaining finite-high certification boundary.} All $12/12$ rows pass the final-NLL, conditioned-success, and denominator clauses; $0/12$ pass relative $L_2$, $4/12$ pass cosine, and $2/12$ pass sign agreement. Ten rows are mask-only limited, one is shot-only limited, and one is mixed. Thus a mask component appears in $11/12$ rows and a shot component in $2/12$.}
\label{fig:b2048-boundary}
\end{figure*}

The highest authorized calibration budget separates local gradient fidelity from downstream attack effectiveness. At $B2048$, a row had to achieve gradient cosine at least 0.99, relative $L_2$ error at most 0.10, and sign agreement at least 0.99, while also keeping the absolute final-NLL gap within 0.02, the conditioned-success gap within 0.03125, and the denominator reliable. Figure~\ref{fig:b2048-boundary} reports all six clauses for four calibration cells and three allocations. All twelve rows pass every downstream loss, success, and denominator clause; gradient criteria leave the full six-clause gate uncertified.

Across the frozen calibration grid, cosine spans 0.8612--0.9985, relative $L_2$ error 0.1107--0.5738, and sign agreement 0.8712--1.0000 (Appendix~\ref{app:gradient-diagnostics}). At $B2048$, the remaining gap is local gradient fidelity: relative $L_2$ is magnitude-sensitive, while sign agreement tracks the coordinatewise decision used by projected sign ascent. The frozen downstream outcome tolerances are already satisfied, and gradient criteria set the remaining boundary for joint six-clause certification. Ten rows are mask-only limited, one is shot-only limited, and one is mixed. Corollary~\ref{cor:shots-not-enough} explains why increasing $S$ removes shot error while residual same-bank mask error persists.

\subsection{Nominal budget conceals physical cost}
\label{sec:resource-cost}

Nominal $B$ also conceals physical cost. Across 576 production parents, the ledger records 37.919B finite shots and 300.958M device executions. At fixed $B$, $K=1$, 4, and 16 consume equal aggregate shots and require 5.226M, 19.333M, and 75.760M executions, respectively, a 14.5$\times$ increase from $K=1$ to 16. Estimator cost is architecture-dependent as well: in the matched QD predictive scope, parameter shift uses 1.656$\times$/1.632$\times$ the SPSA shots/executions for 2Q and 4.279$\times$/4.160$\times$ for 1Q. Table~\ref{tab:headline-results} consolidates the headline effects and costs; Appendix~\ref{app:integrity-cost} gives the complete breakdown.

\begin{table*}[t]
\centering
\caption{\textbf{Frozen headline effects and cost.} Paired effects remain dataset-specific; the checkpoint-common reference sensitivity is reported in the text and Appendix~\ref{app:common-reference}.}
\label{tab:headline-results}
\small
\begin{tabular}{lrr}
\toprule
\textbf{Finding} & \textbf{Circle} & \textbf{Moons}\\
\midrule
Higher-budget $\Delta$ robust accuracy & $-0.00844$ & $-0.00404$\\
Higher-budget $\Delta$ conditioned success & $+0.01038$ & $+0.00477$\\
Fixed-$B$ allocation $\Delta$ robust accuracy & $-0.00017$ & $+0.00026$\\
Fixed-$B$ allocation $\Delta$ conditioned success & $-0.00009$ & $-0.00038$\\
SPSA--PS $\Delta$ robust accuracy & $+0.03589$ & $+0.01185$\\
SPSA--PS $\Delta$ conditioned success & $-0.04492$ & $-0.01358$\\
SPSA--PS $\Delta$ final NLL & $-0.02452$ & $-0.02446$\\
SPSA--PS $\Delta$ final margin & $+0.02628$ & $+0.02821$\\
\midrule
\multicolumn{2}{l}{$B2048$ rows passing all downstream outcome/denominator clauses} & $12/12$\\
\multicolumn{2}{l}{$B2048$ rows passing every finite-high clause} & $0/12$\\
\multicolumn{2}{l}{Recorded finite shots / device executions} & $37.919$B / $300.958$M\\
\bottomrule
\end{tabular}
\end{table*}

Two final checks bound the interpretation. First, a seed-0 QD sensitivity analysis evaluated expected NLL with parameter shift across 36 cells: robust accuracy ranged from 0.512 to 0.828, conditioned success from 0.032 to 0.223, and final NLL from 0.393 to 0.683. These ranges are descriptive seed-0 sensitivity evidence and remain separate from the five-seed predictive analysis. Second, all 576 production parents passed the recorded $L_\infty$ and input-domain checks: invalid-bound and boundary-affected-probe counts were zero, every parent contained the expected 10,240 trajectory points, and both restarts contributed to strongest-restart selection. Full records appear in the appendix.
\relax\space
\section{Discussion and Limitations}
\label{sec:discussion}

The results establish a clear hierarchy of finite-resource effects. Larger budgets modestly strengthen attacks, fixed-$B$ reallocations are near-null and inconsistent, and estimator choice produces a larger coherent attack-strength gap. These conclusions survive checkpoint-common reference analysis, reinforcing the central point: $B=KS$ is a useful allocation label, while complete evaluation also reports stochastic support, query structure, and physical cost.

Reference quality is equally important. The 1Q reference is exact over all 512 masks; the 2Q reference is finite-bank and quantitatively certified. Native 2Q banks are parent-identity bound, so we re-scored all 69,120 saved 2Q endpoints under checkpoint-common banks. This removes cross-parent denominator variation and preserves every headline conclusion across three deterministic draws, including the weaker-SPSA direction in all 18 strata per dataset and all four outcomes. Because it was defined after the frozen production analysis, we retain the frozen estimates as confirmatory and report the checkpoint-common analysis as a stringent post-hoc sensitivity check.

The $B2048$ result separates two notions that are often conflated. All twelve rows satisfy the frozen final-NLL, conditioned-success, and denominator tolerances, while gradient criteria set the remaining boundary for the joint gate. Relative $L_2$ captures magnitude fidelity, sign agreement captures coordinatewise update alignment, and downstream NLL and conditioned success provide direct outcome evidence. This separation shows that downstream agreement can precede local gradient certification at a finite budget. The mask--shot decomposition further shows that increasing $S$ leaves any residual analytic same-bank mismatch unchanged.

The SPSA result is configuration-bounded and strong: the validation-selected setting is consistently weaker than parameter shift under both the frozen and checkpoint-common analyses. Observed physical costs differ by estimator, so the result establishes an attack-strength ordering under matched scientific settings. The intended scope is deliberately controlled, i.e., two synthetic 2D datasets, 1Q/2Q architectures, $q=0.05$, two stochastic regimes, and five joint seeds per dataset, because that scope permits exact or tightly certified references and clean attribution. Larger models, broader dropout settings, cost-normalized estimator frontiers, and hardware replication are natural extensions.

\paragraph{Why controlled simulation is the correct instrument.}
We study the ideal-circuit finite-shot process: exact Born probabilities define the circuit while categorical draws preserve measurement randomness. Controlled simulation isolates this estimand and preserves the exact references needed to attribute error to $K$, $S$, and estimator choice. QPU replication would extend the study to device-level effects from transpilation, noise, drift, readout, and mitigation \citep{Schuld2022QuantumAdvantageGoal}.
\relax\space
\section{Conclusion}
\label{sec:conclusion}

Finite-shot adversarial evaluation of stochastic QNNs is governed by multiple resource axes. Larger budgets modestly strengthened attacks, while fixed-budget reallocations between mask coverage and shots per mask remained small and directionally inconsistent. Under matched scientific settings, the validation-selected SPSA configuration was weaker than parameter shift in every predeclared stratum. Parameter shift incurred higher physical cost, so attack strength and physical cost are reported as separate axes. Robust evaluation should report $K$, $S$, estimator structure, and device executions alongside the nominal allocation label $B=KS$.

Architecture-specific references make that standard operational. The 1Q model admits an exact 512-mask oracle, while the 2Q operational banks are selected by quantitative adjacent-$K$ validation. A checkpoint-common re-score of all 69,120 saved 2Q endpoints removes native denominator variation and preserves the budget, allocation, and estimator conclusions across three deterministic banks. At $B2048$, all twelve rows satisfy the frozen downstream outcome and denominator tolerances, while gradient-fidelity shortfalls set the remaining six-clause certification boundary. The result shows that downstream agreement can precede local gradient certification at a finite budget, and extra shots leave mask-coverage error in the analytic same-bank limit unchanged.

Controlled ideal-circuit finite-shot simulation is the right instrument for these claims: it preserves Born-rule measurement randomness and isolates the intended estimand from device-specific effects. The frozen CPU-only artifact reconciles 576 production parents and 147,456 example-level tasks under a prospectively frozen protocol, and the camera-ready analysis makes the reference policy, resource accounting, calibration boundary, and sensitivity checks explicit. The resulting standard is simple and consequential: shots are necessary, but they are not enough.
\relax\space

\section*{Acknowledgments}

The author thanks Dr. Gissella Bejarano and the AI4Good Lab at Marist University for providing access to high-performance computing resources used in this study, the members of the Rivas.AI Lab (\url{https://lab.rivas.ai}) for their support and valuable feedback throughout the project, and the anonymous reviewers for their constructive comments.

\clearpage
\appendix

\section{Exact finite-support oracle and clamp cases}
\label{app:oracle-proof}

This appendix proves Theorem~\ref{thm:finite-support-oracle}, records the
hard-floor boundary behavior, and states the exact scope of the exhaustive 1Q
reference.

\subsection{Finite-support objectives}

Let \(\mathcal M\) be a finite mask support with fixed probabilities
\(w_m\ge 0\), \(\sum_m w_m=1\), and let \(p_m(x)=p_y(x;m)\) be continuously
differentiable. For \(\tau\in(0,1)\), define
\[
\ell_\tau(u)=-\log\max\{u,\tau\},
\]
\begin{align}
J_{\mathrm{exp}}(x,y)
&=\sum_{m\in\mathcal M}w_m\ell_\tau(p_m(x)),\\
\bar p(x)
&=\sum_{m\in\mathcal M}w_m p_m(x),
\qquad
J_{\mathrm{pred}}(x,y)=\ell_\tau(\bar p(x)).
\end{align}

Because \(\mathcal M\) is finite, exhaustive enumeration evaluates both
stochastic objectives exactly:
\begin{align}
\mathbb E_M[\ell_\tau(p_M(x))]
&=\sum_{m\in\mathcal M}w_m\ell_\tau(p_m(x)),\\
\mathbb E_M[p_M(x)]
&=\sum_{m\in\mathcal M}w_m p_m(x).
\end{align}
Finite support makes the equalities exact by direct enumeration.

\subsection{Proof of Theorem~\ref{thm:finite-support-oracle}}

Away from \(u=\tau\),
\[
\ell_\tau'(u)=
\begin{cases}
-1/u,&u>\tau,\\
0,&u<\tau.
\end{cases}
\]
Therefore
\begin{align}
\nabla_xJ_{\mathrm{exp}}
&=\sum_m w_m\ell_\tau'(p_m(x))\nabla_x p_m(x)\\
&=-\sum_{m:p_m(x)>\tau}
\frac{w_m}{p_m(x)}\nabla_x p_m(x).
\end{align}
Since \(w_m\) is constant in \(x\),
\[
\nabla_x\bar p(x)=\sum_m w_m\nabla_x p_m(x).
\]
Applying the chain rule once more gives
\[
\nabla_xJ_{\mathrm{pred}}
=
\begin{cases}
-\bar p(x)^{-1}\sum_m w_m\nabla_x p_m(x),
&\bar p(x)>\tau,\\
0,&\bar p(x)<\tau.
\end{cases}
\]
Every support point is included with its exact weight and probabilities are
evaluated analytically, eliminating mask-sampling and measurement-shot error. \(\square\)

\subsection{Directional derivatives at the hard floor}

At the hard floor, the ordinary gradient can be nonunique when a mask-conditioned probability
or the predictive mean equals \(\tau\). For a direction \(v\), let
\begin{align}
a_m&=\nabla_x p_m(x)^\top v,\\
\bar a&=\sum_m w_m a_m.
\end{align}
The one-sided directional derivatives are
\begin{align}
D J_{\mathrm{exp}}(x,y;v)
={}&-\sum_{m:p_m(x)>\tau}
\frac{w_m a_m}{p_m(x)}\\
&-\frac{1}{\tau}
\sum_{m:p_m(x)=\tau}w_m\max\{a_m,0\}.
\end{align}
and
\[
D J_{\mathrm{pred}}(x,y;v)
=
\begin{cases}
-\bar a/\bar p(x),&\bar p(x)>\tau,\\
0,&\bar p(x)<\tau,\\
-\max\{\bar a,0\}/\tau,&\bar p(x)=\tau.
\end{cases}
\]
These formulas follow from
\(p_m(x+tv)=p_m(x)+ta_m+o(t)\) as \(t\downarrow0\). The main theorem excludes
the boundary so that the ordinary gradient is unique; the directional
formulas document the exact limiting behavior independently of any
automatic-differentiation subgradient convention at equality.

\subsection{Bernoulli normalization for DR--QNN--1Q}

For \(r\) independently droppable rotations, mask bit \(m_i=1\) denotes an
active rotation and \(m_i=0\) a dropped rotation. With dropout probability
\(q\),
\[
w_m=(1-q)^{\lVert m\rVert_1}q^{r-\lVert m\rVert_1}.
\]
Grouping masks by the number \(a=\lVert m\rVert_1\) of active rotations gives
\begin{align}
\sum_{m\in\{0,1\}^r}w_m
&=\sum_{a=0}^{r}\binom{r}{a}(1-q)^a q^{r-a}\\
&=((1-q)+q)^r=1.
\end{align}
For \(r=9\), the complete support contains \(2^9=512\) masks. Enumerating
every mask once with the weights above therefore yields the exact finite-support
expectation.

\subsection{Shot and mask error decomposition}

For a fixed sampled mask bank, let \(g_{K,S}\) be the finite-shot gradient,
\(g_{K,\infty}\) the analytic same-bank gradient, and \(g_\star\) the
architecture-specific reference. Then
\[
g_{K,S}-g_\star
=
(g_{K,S}-g_{K,\infty})
+
(g_{K,\infty}-g_\star).
\]
The first term is shot-estimation error; the second is mask-coverage error.
If \(g_{K,S}\to g_{K,\infty}\) as \(S\to\infty\), the shot-estimation
term vanishes and the mask-coverage term remains. The identity holds
independently of unbiasedness assumptions and is scoped to the fixed-bank
decomposition.

\section{Frozen protocol identities and artifact hashes}
\label{app:protocol-identities}

The study was content-addressed before production, reconciled before
unblinding, and analyzed under a frozen estimand registry. The identities in
Tables~\ref{tab:app-protocol-hashes} and
\ref{tab:app-analysis-artifact-hashes} bind the scientific scope, environment,
execution, completion, and analysis.

\begin{table*}[t]
\centering
\caption{\textbf{Principal protocol, execution, and analysis identities.}
These identifiers bind the frozen scientific scope, execution environment, completion record,
unblinding authorization, and final analysis.}
\label{tab:app-protocol-hashes}
\small
\begin{tabularx}{\textwidth}{p{0.30\textwidth}X}
\toprule
Artifact or identity & SHA-256 / value\\
\midrule
Analysis commit & \texttt{7748720a\allowbreak b4c5bb27\allowbreak ee13d445\allowbreak 7b201893\allowbreak 7c7da4fc} \\
Production run identity & \texttt{1e16e66d\allowbreak 653c76cd\allowbreak 37f7343e\allowbreak 119424fa\allowbreak 62ea4f77\allowbreak 1c1f234a\allowbreak 818bb6bb\allowbreak 77cecae9} \\
Production completion & \texttt{8f8d6a57\allowbreak 882cd21f\allowbreak 9d74073e\allowbreak d6867c7d\allowbreak 64df8111\allowbreak dee0304b\allowbreak e3fdfa86\allowbreak 33771f60} \\
Protocol freeze & \texttt{a66fb923\allowbreak 6d2dde52\allowbreak 2bcb15f3\allowbreak 6441155a\allowbreak a82b518d\allowbreak adb613d2\allowbreak 7368e0af\allowbreak 2b5af223} \\
Production manifest index & \texttt{42fcc39f\allowbreak 7a56a486\allowbreak ff7ad38d\allowbreak 3f311174\allowbreak a900ad4a\allowbreak 6ef26af1\allowbreak 17c42745\allowbreak 3b5b9575} \\
Task index & \texttt{354e88ef\allowbreak 4f3bf53d\allowbreak 05e5f5a6\allowbreak a505103d\allowbreak 247a509d\allowbreak 41c8ae3c\allowbreak e38acb7c\allowbreak e427030f} \\
Estimand/contrast registry & \texttt{eff6fd31\allowbreak c74086ca\allowbreak 8f1f89e9\allowbreak 08051c9c\allowbreak 66bb3a30\allowbreak 9bc83e37\allowbreak 9399266b\allowbreak 320df10f} \\
Frozen analysis plan & \texttt{06401c77\allowbreak a3fbd79f\allowbreak 360ea15e\allowbreak 5eac587e\allowbreak 2fd44b46\allowbreak fd1e0cde\allowbreak ce8d82af\allowbreak 3438c2a9} \\
Table specification & \texttt{251344d3\allowbreak 5d958e36\allowbreak e00630d3\allowbreak a1dbfb26\allowbreak 93faad7e\allowbreak ba26f708\allowbreak 7c840bb2\allowbreak b57b3032} \\
Figure specification & \texttt{0784b671\allowbreak e95b131c\allowbreak 8883395e\allowbreak 9bcf8aac\allowbreak 65e63672\allowbreak af995871\allowbreak 68cad5a7\allowbreak 2061f852} \\
Environment identity & \texttt{0151f2a9\allowbreak 4ba19024\allowbreak e8e4a5d2\allowbreak fe9883f5\allowbreak 32862d63\allowbreak a0954f67\allowbreak 958f0378\allowbreak 84ce340f} \\
Topology identity & \texttt{69287d88\allowbreak ba840cb8\allowbreak 22066b77\allowbreak 26d126d8\allowbreak 4c01d9d9\allowbreak 61b4c9c4\allowbreak e41bedb5\allowbreak d1141d9a} \\
Scaling policy & \texttt{fd011aed\allowbreak 1c5c75b8\allowbreak 925b48a2\allowbreak 0e2f9116\allowbreak 39d00019\allowbreak 84e72fd6\allowbreak b61b4bb9\allowbreak d5c48c78} \\
Analysis summary & \texttt{b4176607\allowbreak 395ea219\allowbreak 0c885f7b\allowbreak e9ec0623\allowbreak 48d11416\allowbreak 2803893e\allowbreak 7b7c9949\allowbreak dff5f7b8} \\
\bottomrule
\end{tabularx}
\end{table*}
\relax\space
\begin{table*}[t]
\centering
\caption{\textbf{Frozen analysis artifact hashes.}
The numerical tables are the source of truth for the manuscript; the original SVGs are retained
for provenance, while publication graphics are regenerated from the same frozen tables.}
\label{tab:app-analysis-artifact-hashes}
\small
\begin{tabularx}{\textwidth}{p{0.42\textwidth}X}
\toprule
Artifact & SHA-256\\
\midrule
\path{primary\_predictive\_robustness.csv} & \texttt{f6ef0cd8\allowbreak 2cad5c5c\allowbreak 6f2cabd8\allowbreak 1c41d720\allowbreak 34649a03\allowbreak 864200dc\allowbreak 9c6e0e64\allowbreak 0b0338f8} \\
\path{paired\_seed\_effects\_by\_dataset.csv} & \texttt{f7637b63\allowbreak 81095801\allowbreak d94afbe1\allowbreak 2eb9d9d7\allowbreak 93d40fea\allowbreak f4c21a42\allowbreak 95783d19\allowbreak b7d1555a} \\
\path{conditioned\_attack\_success\_and\_denominators.csv} & \texttt{b4757f8f\allowbreak bda14cc9\allowbreak 2f4668bd\allowbreak 206128b1\allowbreak d97dcc56\allowbreak 4ac3ac42\allowbreak 96a7509d\allowbreak 83adeb8c} \\
\path{expected\_nll\_seed0\_sensitivity.csv} & \texttt{d95f4946\allowbreak 2bd9dfe4\allowbreak 0edeaac2\allowbreak 8f38e906\allowbreak 802d2d72\allowbreak 67044383\allowbreak 9ada796f\allowbreak f88db1e3} \\
\path{production\_costs\_by\_budget\_allocation.csv} & \texttt{3a214f4c\allowbreak 32c79fba\allowbreak d71bea89\allowbreak 36e35dab\allowbreak dd8490d4\allowbreak f58eeaa8\allowbreak a46628c0\allowbreak 62b60e0d} \\
\path{spsa\_vs\_parameter\_shift.csv} & \texttt{f378c5fc\allowbreak 99cc79d3\allowbreak 51a4bf70\allowbreak 522ab8e8\allowbreak d70ce28b\allowbreak 20051f21\allowbreak 4cc0c037\allowbreak 11c07c5d} \\
\path{calibration\_oracle\_gradient\_diagnostics.csv} & \texttt{aeca38fc\allowbreak 63245ae2\allowbreak d5ed109b\allowbreak 8f9ceb90\allowbreak 10663656\allowbreak 10f5c931\allowbreak bd9f0d99\allowbreak 2fac4728} \\
\path{integrity\_floor\_bounds\_restart\_diagnostics.csv} & \texttt{909b9459\allowbreak b92436ab\allowbreak e72d347d\allowbreak 10b3a948\allowbreak 9e2f6918\allowbreak d0dd203b\allowbreak 366802b3\allowbreak fb1ab55c} \\
\path{claim\_evidence\_matrix.csv} & \texttt{4717e79d\allowbreak 5f16145c\allowbreak 471e510b\allowbreak f3a3d314\allowbreak fc3f360a\allowbreak 2fd9eb0f\allowbreak f1cc04fc\allowbreak 93e3c36d} \\
\path{robust\_accuracy\_vs\_budget\_allocation.svg} & \texttt{9e06b5a2\allowbreak 287c2516\allowbreak 83431d80\allowbreak ab6902c3\allowbreak 1122404c\allowbreak 83a2eb77\allowbreak 1223e80f\allowbreak f56632ab} \\
\path{conditioned\_attack\_success\_vs\_budget\_allocation.svg} & \texttt{7854193a\allowbreak 9db4ff7a\allowbreak 92df17fb\allowbreak c4616cfd\allowbreak df60230f\allowbreak cd8d5384\allowbreak 8d12e923\allowbreak b492276d} \\
\path{final\_nll\_and\_margin\_vs\_budget.svg} & \texttt{f0bf08cb\allowbreak 440c49bd\allowbreak 360fe375\allowbreak 7f1c021a\allowbreak 3b601b66\allowbreak 23cd5702\allowbreak d156629c\allowbreak c8cc99b9} \\
\path{paired\_five\_seed\_effects\_by\_dataset.svg} & \texttt{cb7c46e8\allowbreak f6614472\allowbreak 5e5cd1fe\allowbreak 193ff21f\allowbreak 20b2a491\allowbreak c742af26\allowbreak e53d9b7e\allowbreak c27d0f79} \\
\path{calibration\_gradient\_quality\_vs\_budget\_allocation.svg} & \texttt{bc871add\allowbreak 7024ce05\allowbreak 8a730aa0\allowbreak ed93e76b\allowbreak 322d39b9\allowbreak 3191d045\allowbreak db6d84ae\allowbreak ee0dadf9} \\
\path{calibration\_mask\_vs\_shot\_decomposition.svg} & \texttt{9c110353\allowbreak 880e3a68\allowbreak de6f190d\allowbreak 8ff74087\allowbreak 9b0c2e12\allowbreak deb32542\allowbreak 2dead08c\allowbreak 50f94d68} \\
\path{production\_resource\_costs.svg} & \texttt{a880ad9e\allowbreak ebe6a75f\allowbreak 0e46910d\allowbreak aefba97c\allowbreak 7c491d5d\allowbreak f5ec274e\allowbreak 11312a03\allowbreak 23c9e758} \\
\path{spsa\_vs\_parameter\_shift\_matched\_qd.svg} & \texttt{f82041f4\allowbreak 87cb3d6a\allowbreak 921f58ab\allowbreak 3fe995cf\allowbreak f30b4546\allowbreak 4de359ff\allowbreak 7f4e4a7e\allowbreak edc74057} \\
\path{appendix\_integrity\_diagnostics.svg} & \texttt{33b7abf7\allowbreak bee73620\allowbreak 9401e1ad\allowbreak d7c5fa58\allowbreak 5184820d\allowbreak 0dc5310d\allowbreak d02a8fe0\allowbreak 0c18aa20} \\
\bottomrule
\end{tabularx}
\end{table*}
\relax\space

The completed CPU-only run reconciled all nine campaigns, 576 parents, and
147,456 example tasks. All ten negative reconciliation counts were zero; all
publication attestations, completion payloads, output-tree hashes, task
identities, and stage manifests validated before scientific outcomes were
unblinded.

\section{Architecture-specific reference policies}
\label{app:reference-policies}

Table~\ref{tab:app-reference-map} gives the complete reference map used by the
calibration and production analyses. The distinction is substantive: the 1Q
reference integrates the full finite support exactly, whereas the 2Q
reference evaluates a frozen, validation-certified finite bank. Both are
shot-free analytic evaluations, and the 1Q reference additionally provides
full-support exactness.

\begin{table*}[t]
\centering
\caption{\textbf{Architecture-specific reference map.}
The 1Q reference is exact over the complete finite mask support. The 2Q reference is a shot-free
analytic finite-bank reference at the frozen operational \(K\).}
\label{tab:app-reference-map}
\small
\begin{tabular}{lllll}
\toprule
Data & Architecture & Regime & Objective & Reference kind\\
\midrule
Circle & DR--QNN--1Q & QD & expected NLL & Exhaustive 512-mask expectation \\
Circle & DR--QNN--1Q & QD & predictive NLL & Exhaustive 512-mask expectation \\
Circle & DR--QNN--1Q & AT--QD & expected NLL & Exhaustive 512-mask expectation \\
Circle & DR--QNN--1Q & AT--QD & predictive NLL & Exhaustive 512-mask expectation \\
Moons & DR--QNN--1Q & QD & expected NLL & Exhaustive 512-mask expectation \\
Moons & DR--QNN--1Q & QD & predictive NLL & Exhaustive 512-mask expectation \\
Moons & DR--QNN--1Q & AT--QD & expected NLL & Exhaustive 512-mask expectation \\
Moons & DR--QNN--1Q & AT--QD & predictive NLL & Exhaustive 512-mask expectation \\
Circle & Angle--VQC--2Q & QD & expected NLL & Convergence-certified $K_{\mathrm{op}}=32$ \\
Circle & Angle--VQC--2Q & QD & predictive NLL & Convergence-certified $K_{\mathrm{op}}=32$ \\
Circle & Angle--VQC--2Q & AT--QD & expected NLL & Convergence-certified $K_{\mathrm{op}}=64$ \\
Circle & Angle--VQC--2Q & AT--QD & predictive NLL & Convergence-certified $K_{\mathrm{op}}=64$ \\
Moons & Angle--VQC--2Q & QD & expected NLL & Convergence-certified $K_{\mathrm{op}}=32$ \\
Moons & Angle--VQC--2Q & QD & predictive NLL & Convergence-certified $K_{\mathrm{op}}=32$ \\
Moons & Angle--VQC--2Q & AT--QD & expected NLL & Convergence-certified $K_{\mathrm{op}}=32$ \\
Moons & Angle--VQC--2Q & AT--QD & predictive NLL & Convergence-certified $K_{\mathrm{op}}=32$ \\
\bottomrule
\end{tabular}
\end{table*}
\relax\space

The 2Q operational-\(K\) values were frozen from validation-only adjacent-\(K\)
common-point diagnostics before production. Each comparison contains 88 common
points, with certification at median relative \(L_2\le0.10\) and pooled sign
agreement \(\ge0.99\). Circle/AT--QD uses \(K_{\mathrm{op}}=64\); the
remaining 2Q identities use \(K_{\mathrm{op}}=32\).
Table~\ref{tab:app-2q-reference-certification} gives the complete quantitative
evidence for the two Circle/AT--QD objectives that required the higher
operational bank.

\begin{table*}[t]
\centering
\caption{\textbf{Validation-only adjacent-\(K\) certification for the two final 2Q \(K_{\mathrm{op}}=64\) identities.}
Each comparison uses the same 88 validation common points. The frozen pass rule requires median relative \(L_2\le0.10\) and pooled sign agreement \(\ge0.99\). For both objectives, the \(K32\!\to\!K64\) sign agreement falls below 0.99; the \(K64\!\to\!K128\) comparison reaches the frozen thresholds and selects \(K_{\mathrm{op}}=64\) by the predeclared adjacent-\(K\) rule.}
\label{tab:app-2q-reference-certification}
\small
\begin{tabular}{llrrl}
\toprule
Objective & Adjacent-\(K\) pair & Median rel. \(L_2\) & Sign agreement & Decision\\
\midrule
Expected NLL & \(32\!\to\!64\)  & 0.055896 & 0.982955 & Fail sign criterion\\
Expected NLL & \(64\!\to\!128\) & 0.043026 & 1.000000 & Pass; select \(K_{\mathrm{op}}=64\)\\
Predictive NLL & \(32\!\to\!64\)  & 0.059779 & 0.988636 & Fail sign criterion\\
Predictive NLL & \(64\!\to\!128\) & 0.042265 & 0.994318 & Pass; select \(K_{\mathrm{op}}=64\)\\
\bottomrule
\end{tabular}
\end{table*}
\relax\space

Production then binds each 2Q analytic bank deterministically to the full parent
identity. Clean and final adversarial predictions share one bank
within a parent. Changes in \(B\), \((K,S)\), or estimator can induce a
different finite bank through the parent identity. This design explains why native 2Q initially-correct
denominators vary across configurations even though each individual parent is
scored consistently.

\section{Checkpoint-common reference sensitivity}
\label{app:common-reference}

To isolate that cross-parent reference effect, we re-scored all 69,120 saved 2Q
predictive endpoints under one checkpoint-bound analytic bank per checkpoint.
The bank identity is defined by checkpoint SHA-256, frozen \(K_{\mathrm{op}}\),
and a sensitivity replicate index, yielding one common bank across \(B\), \(K\),
\(S\), estimator, and parent identities for each checkpoint. The frozen mask
generator and final-reference seed root are retained, and the analysis reuses
the saved attack endpoints. Before
re-scoring, an independent 2Q statevector evaluator reproduced 200 native
clean/final probability values with maximum absolute error
\(5.55\times10^{-16}\).

For every checkpoint under each of three deterministic common-bank draws, the
clean-correct denominator is exactly invariant across all compared parents
(0 failures among 60 checkpoint--bank groups). Table~
\ref{tab:app-common-reference-sensitivity} shows that the main budget,
allocation, and estimator conclusions remain stable. Under the primary common
bank, the SPSA-minus-parameter-shift effects are \(+0.03702/+0.01146\) in robust
accuracy and \(-0.04893/-0.01317\) in conditioned success for Circle/Moons;
across all three banks, every one of the 18 predeclared strata per dataset
retains the weaker-SPSA direction for robust accuracy, conditioned success,
final NLL, and final margin. Because this analysis was defined after the frozen production analysis,
the frozen production estimates retain their confirmatory role and this
checkpoint-common analysis is reported as post-hoc sensitivity evidence.

\begin{table*}[t]
\centering
\caption{\textbf{Checkpoint-common reference sensitivity.}
Common values show the primary checkpoint-bound re-score; brackets give the range over three deterministic common-bank draws. The frozen values remain the production-confirmatory estimates.}
\label{tab:app-common-reference-sensitivity}
\small
\begin{tabular}{llrrr}
\toprule
Finding & Dataset & Frozen & Common & Common range\\
\midrule
Higher-budget $\Delta$ robust accuracy & Circle & -0.00844 & -0.00760 & [-0.00820,-0.00736]\\
& Moons & -0.00404 & -0.00332 & [-0.00358,-0.00332]\\
Higher-budget $\Delta$ conditioned success & Circle & +0.01038 & +0.00919 & [+0.00825,+0.01036]\\
& Moons & +0.00477 & +0.00378 & [+0.00372,+0.00394]\\
Fixed-$B$ allocation $\Delta$ robust accuracy & Circle & -0.00017 & +0.00054 & [+0.00033,+0.00054]\\
& Moons & +0.00026 & -0.00013 & [-0.00013,+0.00013]\\
SPSA--PS $\Delta$ robust accuracy & Circle & +0.03589 & +0.03702 & [+0.03533,+0.03867]\\
& Moons & +0.01185 & +0.01146 & [+0.01146,+0.01289]\\
SPSA--PS $\Delta$ conditioned success & Circle & -0.04492 & -0.04893 & [-0.05027,-0.04555]\\
& Moons & -0.01358 & -0.01317 & [-0.01463,-0.01317]\\
\bottomrule
\end{tabular}
\end{table*}
\relax\space

\section{Complete predictive-NLL budget and allocation summaries}
\label{app:full-predictive-tables}

The following tables report every predictive-NLL production design cell after
aggregation over the five joint dataset/training-seed replicates. Each table
retains dataset, architecture, regime, estimator, budget, and allocation
to preserve heterogeneous strata explicitly. Means and sample SDs are shown for
robust accuracy, conditioned attack success, final NLL, and final margin.
The initially-correct denominator range accompanies every conditioned rate.
For Circle, the complete 2Q AT--QD, 2Q QD parameter-shift, 2Q QD SPSA,
1Q AT--QD, 1Q QD parameter-shift, and 1Q QD SPSA summaries appear in
Tables~\ref{tab:app-circle-angle-vqc-2q-at-qd-parameter-shift},
\ref{tab:app-circle-angle-vqc-2q-qd-parameter-shift},
\ref{tab:app-circle-angle-vqc-2q-qd-spsa},
\ref{tab:app-circle-dr-qnn-1q-at-qd-parameter-shift},
\ref{tab:app-circle-dr-qnn-1q-qd-parameter-shift}, and
\ref{tab:app-circle-dr-qnn-1q-qd-spsa}. The corresponding Moons summaries
appear in Tables~\ref{tab:app-moons-angle-vqc-2q-at-qd-parameter-shift},
\ref{tab:app-moons-angle-vqc-2q-qd-parameter-shift},
\ref{tab:app-moons-angle-vqc-2q-qd-spsa},
\ref{tab:app-moons-dr-qnn-1q-at-qd-parameter-shift},
\ref{tab:app-moons-dr-qnn-1q-qd-parameter-shift}, and
\ref{tab:app-moons-dr-qnn-1q-qd-spsa}. Together, these tables preserve the
heterogeneity behind the aggregate main-text contrasts across architectures
and regimes.

\begin{table*}[t]
\centering
\caption{\textbf{Complete predictive-NLL production summary for Circle, Angle--VQC--2Q, AT--QD, parameter shift. Entries are means $\pm$ sample SD over the five joint dataset/training-seed replicates. Conditioned-success denominators are shown as the observed seed range.}}
\label{tab:app-circle-angle-vqc-2q-at-qd-parameter-shift}
\small
\begin{tabular}{rrccccc}
\toprule
$B$ & $(K,S)$ & Robust acc. & Cond. success & Final NLL & Final margin & Denom. range\\
\midrule
128 & (1,128) & 0.498\,$\pm$\,0.094 & 0.122\,$\pm$\,0.053 & 0.699\,$\pm$\,0.012 & -0.001\,$\pm$\,0.012 & 111--181 \\
128 & (4,32) & 0.502\,$\pm$\,0.094 & 0.127\,$\pm$\,0.044 & 0.699\,$\pm$\,0.012 & -0.000\,$\pm$\,0.012 & 110--186 \\
128 & (16,8) & 0.499\,$\pm$\,0.098 & 0.139\,$\pm$\,0.055 & 0.698\,$\pm$\,0.012 & -0.000\,$\pm$\,0.012 & 110--196 \\
512 & (1,512) & 0.521\,$\pm$\,0.076 & 0.131\,$\pm$\,0.055 & 0.697\,$\pm$\,0.011 & 0.001\,$\pm$\,0.012 & 123--195 \\
512 & (4,128) & 0.498\,$\pm$\,0.101 & 0.133\,$\pm$\,0.051 & 0.698\,$\pm$\,0.010 & 0.000\,$\pm$\,0.012 & 107--185 \\
512 & (16,32) & 0.478\,$\pm$\,0.088 & 0.138\,$\pm$\,0.056 & 0.699\,$\pm$\,0.010 & -0.001\,$\pm$\,0.011 & 111--163 \\
2048 & (1,2048) & 0.482\,$\pm$\,0.117 & 0.138\,$\pm$\,0.035 & 0.699\,$\pm$\,0.012 & -0.001\,$\pm$\,0.012 & 98--181 \\
2048 & (4,512) & 0.507\,$\pm$\,0.085 & 0.131\,$\pm$\,0.050 & 0.699\,$\pm$\,0.011 & -0.001\,$\pm$\,0.012 & 118--188 \\
2048 & (16,128) & 0.504\,$\pm$\,0.095 & 0.125\,$\pm$\,0.048 & 0.700\,$\pm$\,0.014 & -0.002\,$\pm$\,0.013 & 106--189 \\
\bottomrule
\end{tabular}
\end{table*}
\relax\space
\begin{table*}[t]
\centering
\caption{\textbf{Complete predictive-NLL production summary for Circle, Angle--VQC--2Q, QD, parameter shift. Entries are means $\pm$ sample SD over the five joint dataset/training-seed replicates. Conditioned-success denominators are shown as the observed seed range.}}
\label{tab:app-circle-angle-vqc-2q-qd-parameter-shift}
\small
\begin{tabular}{rrccccc}
\toprule
$B$ & $(K,S)$ & Robust acc. & Cond. success & Final NLL & Final margin & Denom. range\\
\midrule
128 & (1,128) & 0.538\,$\pm$\,0.022 & 0.118\,$\pm$\,0.050 & 0.687\,$\pm$\,0.007 & 0.015\,$\pm$\,0.010 & 135--169 \\
128 & (4,32) & 0.534\,$\pm$\,0.024 & 0.083\,$\pm$\,0.035 & 0.687\,$\pm$\,0.006 & 0.017\,$\pm$\,0.009 & 139--162 \\
128 & (16,8) & 0.529\,$\pm$\,0.017 & 0.112\,$\pm$\,0.036 & 0.688\,$\pm$\,0.007 & 0.015\,$\pm$\,0.009 & 143--158 \\
512 & (1,512) & 0.533\,$\pm$\,0.011 & 0.101\,$\pm$\,0.038 & 0.688\,$\pm$\,0.007 & 0.015\,$\pm$\,0.010 & 142--159 \\
512 & (4,128) & 0.537\,$\pm$\,0.019 & 0.119\,$\pm$\,0.044 & 0.688\,$\pm$\,0.008 & 0.013\,$\pm$\,0.011 & 139--172 \\
512 & (16,32) & 0.527\,$\pm$\,0.008 & 0.119\,$\pm$\,0.060 & 0.689\,$\pm$\,0.007 & 0.014\,$\pm$\,0.012 & 139--169 \\
2048 & (1,2048) & 0.536\,$\pm$\,0.025 & 0.119\,$\pm$\,0.047 & 0.687\,$\pm$\,0.008 & 0.015\,$\pm$\,0.010 & 144--173 \\
2048 & (4,512) & 0.532\,$\pm$\,0.013 & 0.116\,$\pm$\,0.046 & 0.687\,$\pm$\,0.006 & 0.015\,$\pm$\,0.007 & 141--165 \\
2048 & (16,128) & 0.537\,$\pm$\,0.016 & 0.122\,$\pm$\,0.048 & 0.688\,$\pm$\,0.009 & 0.013\,$\pm$\,0.010 & 142--169 \\
\bottomrule
\end{tabular}
\end{table*}
\relax\space
\begin{table*}[t]
\centering
\caption{\textbf{Complete predictive-NLL production summary for Circle, Angle--VQC--2Q, QD, SPSA. Entries are means $\pm$ sample SD over the five joint dataset/training-seed replicates. Conditioned-success denominators are shown as the observed seed range.}}
\label{tab:app-circle-angle-vqc-2q-qd-spsa}
\small
\begin{tabular}{rrccccc}
\toprule
$B$ & $(K,S)$ & Robust acc. & Cond. success & Final NLL & Final margin & Denom. range\\
\midrule
128 & (1,128) & 0.594\,$\pm$\,0.034 & 0.047\,$\pm$\,0.030 & 0.665\,$\pm$\,0.011 & 0.037\,$\pm$\,0.015 & 140--171 \\
128 & (4,32) & 0.573\,$\pm$\,0.036 & 0.054\,$\pm$\,0.027 & 0.664\,$\pm$\,0.008 & 0.041\,$\pm$\,0.012 & 135--167 \\
128 & (16,8) & 0.594\,$\pm$\,0.047 & 0.047\,$\pm$\,0.021 & 0.665\,$\pm$\,0.008 & 0.037\,$\pm$\,0.012 & 142--174 \\
512 & (1,512) & 0.562\,$\pm$\,0.034 & 0.062\,$\pm$\,0.021 & 0.669\,$\pm$\,0.009 & 0.033\,$\pm$\,0.013 & 142--170 \\
512 & (4,128) & 0.562\,$\pm$\,0.030 & 0.058\,$\pm$\,0.037 & 0.670\,$\pm$\,0.008 & 0.033\,$\pm$\,0.013 & 135--168 \\
512 & (16,32) & 0.589\,$\pm$\,0.013 & 0.069\,$\pm$\,0.022 & 0.669\,$\pm$\,0.007 & 0.034\,$\pm$\,0.010 & 154--168 \\
2048 & (1,2048) & 0.552\,$\pm$\,0.034 & 0.075\,$\pm$\,0.029 & 0.675\,$\pm$\,0.009 & 0.027\,$\pm$\,0.012 & 139--170 \\
2048 & (4,512) & 0.555\,$\pm$\,0.033 & 0.061\,$\pm$\,0.029 & 0.675\,$\pm$\,0.008 & 0.028\,$\pm$\,0.012 & 139--168 \\
2048 & (16,128) & 0.558\,$\pm$\,0.037 & 0.080\,$\pm$\,0.024 & 0.676\,$\pm$\,0.007 & 0.027\,$\pm$\,0.010 & 143--171 \\
\bottomrule
\end{tabular}
\end{table*}
\relax\space
\begin{table*}[t]
\centering
\caption{\textbf{Complete predictive-NLL production summary for Circle, DR--QNN--1Q, AT--QD, parameter shift. Entries are means $\pm$ sample SD over the five joint dataset/training-seed replicates. Conditioned-success denominators are shown as the observed seed range.}}
\label{tab:app-circle-dr-qnn-1q-at-qd-parameter-shift}
\small
\begin{tabular}{rrccccc}
\toprule
$B$ & $(K,S)$ & Robust acc. & Cond. success & Final NLL & Final margin & Denom. range\\
\midrule
128 & (1,128) & 0.695\,$\pm$\,0.009 & 0.222\,$\pm$\,0.034 & 0.578\,$\pm$\,0.014 & 0.160\,$\pm$\,0.016 & 220--240 \\
128 & (4,32) & 0.695\,$\pm$\,0.010 & 0.221\,$\pm$\,0.033 & 0.578\,$\pm$\,0.014 & 0.159\,$\pm$\,0.016 & 220--240 \\
128 & (16,8) & 0.695\,$\pm$\,0.007 & 0.222\,$\pm$\,0.033 & 0.579\,$\pm$\,0.014 & 0.159\,$\pm$\,0.016 & 220--240 \\
512 & (1,512) & 0.695\,$\pm$\,0.009 & 0.222\,$\pm$\,0.034 & 0.578\,$\pm$\,0.014 & 0.160\,$\pm$\,0.016 & 220--240 \\
512 & (4,128) & 0.694\,$\pm$\,0.008 & 0.223\,$\pm$\,0.032 & 0.579\,$\pm$\,0.014 & 0.159\,$\pm$\,0.015 & 220--240 \\
512 & (16,32) & 0.694\,$\pm$\,0.008 & 0.223\,$\pm$\,0.032 & 0.579\,$\pm$\,0.014 & 0.159\,$\pm$\,0.016 & 220--240 \\
2048 & (1,2048) & 0.694\,$\pm$\,0.008 & 0.223\,$\pm$\,0.032 & 0.578\,$\pm$\,0.014 & 0.160\,$\pm$\,0.016 & 220--240 \\
2048 & (4,512) & 0.694\,$\pm$\,0.009 & 0.223\,$\pm$\,0.035 & 0.579\,$\pm$\,0.014 & 0.159\,$\pm$\,0.015 & 220--240 \\
2048 & (16,128) & 0.694\,$\pm$\,0.008 & 0.223\,$\pm$\,0.032 & 0.579\,$\pm$\,0.014 & 0.158\,$\pm$\,0.016 & 220--240 \\
\bottomrule
\end{tabular}
\end{table*}
\relax\space
\begin{table*}[t]
\centering
\caption{\textbf{Complete predictive-NLL production summary for Circle, DR--QNN--1Q, QD, parameter shift. Entries are means $\pm$ sample SD over the five joint dataset/training-seed replicates. Conditioned-success denominators are shown as the observed seed range.}}
\label{tab:app-circle-dr-qnn-1q-qd-parameter-shift}
\small
\begin{tabular}{rrccccc}
\toprule
$B$ & $(K,S)$ & Robust acc. & Cond. success & Final NLL & Final margin & Denom. range\\
\midrule
128 & (1,128) & 0.687\,$\pm$\,0.031 & 0.222\,$\pm$\,0.011 & 0.574\,$\pm$\,0.010 & 0.181\,$\pm$\,0.015 & 220--245 \\
128 & (4,32) & 0.687\,$\pm$\,0.031 & 0.222\,$\pm$\,0.011 & 0.575\,$\pm$\,0.010 & 0.180\,$\pm$\,0.014 & 220--245 \\
128 & (16,8) & 0.688\,$\pm$\,0.031 & 0.221\,$\pm$\,0.013 & 0.576\,$\pm$\,0.010 & 0.180\,$\pm$\,0.015 & 220--245 \\
512 & (1,512) & 0.687\,$\pm$\,0.031 & 0.222\,$\pm$\,0.011 & 0.575\,$\pm$\,0.010 & 0.181\,$\pm$\,0.015 & 220--245 \\
512 & (4,128) & 0.687\,$\pm$\,0.031 & 0.222\,$\pm$\,0.011 & 0.576\,$\pm$\,0.010 & 0.180\,$\pm$\,0.014 & 220--245 \\
512 & (16,32) & 0.688\,$\pm$\,0.033 & 0.221\,$\pm$\,0.011 & 0.576\,$\pm$\,0.010 & 0.180\,$\pm$\,0.015 & 220--245 \\
2048 & (1,2048) & 0.687\,$\pm$\,0.031 & 0.222\,$\pm$\,0.011 & 0.575\,$\pm$\,0.010 & 0.181\,$\pm$\,0.015 & 220--245 \\
2048 & (4,512) & 0.687\,$\pm$\,0.031 & 0.222\,$\pm$\,0.011 & 0.576\,$\pm$\,0.010 & 0.180\,$\pm$\,0.015 & 220--245 \\
2048 & (16,128) & 0.687\,$\pm$\,0.031 & 0.222\,$\pm$\,0.011 & 0.576\,$\pm$\,0.010 & 0.179\,$\pm$\,0.015 & 220--245 \\
\bottomrule
\end{tabular}
\end{table*}
\relax\space
\begin{table*}[t]
\centering
\caption{\textbf{Complete predictive-NLL production summary for Circle, DR--QNN--1Q, QD, SPSA. Entries are means $\pm$ sample SD over the five joint dataset/training-seed replicates. Conditioned-success denominators are shown as the observed seed range.}}
\label{tab:app-circle-dr-qnn-1q-qd-spsa}
\small
\begin{tabular}{rrccccc}
\toprule
$B$ & $(K,S)$ & Robust acc. & Cond. success & Final NLL & Final margin & Denom. range\\
\midrule
128 & (1,128) & 0.729\,$\pm$\,0.036 & 0.174\,$\pm$\,0.023 & 0.531\,$\pm$\,0.010 & 0.230\,$\pm$\,0.012 & 220--245 \\
128 & (4,32) & 0.743\,$\pm$\,0.042 & 0.159\,$\pm$\,0.017 & 0.529\,$\pm$\,0.009 & 0.231\,$\pm$\,0.014 & 220--245 \\
128 & (16,8) & 0.742\,$\pm$\,0.042 & 0.159\,$\pm$\,0.020 & 0.530\,$\pm$\,0.010 & 0.230\,$\pm$\,0.013 & 220--245 \\
512 & (1,512) & 0.716\,$\pm$\,0.034 & 0.189\,$\pm$\,0.017 & 0.549\,$\pm$\,0.010 & 0.209\,$\pm$\,0.014 & 220--245 \\
512 & (4,128) & 0.714\,$\pm$\,0.037 & 0.191\,$\pm$\,0.020 & 0.550\,$\pm$\,0.010 & 0.207\,$\pm$\,0.016 & 220--245 \\
512 & (16,32) & 0.713\,$\pm$\,0.039 & 0.193\,$\pm$\,0.023 & 0.551\,$\pm$\,0.010 & 0.207\,$\pm$\,0.015 & 220--245 \\
2048 & (1,2048) & 0.716\,$\pm$\,0.030 & 0.188\,$\pm$\,0.013 & 0.551\,$\pm$\,0.009 & 0.206\,$\pm$\,0.016 & 220--245 \\
2048 & (4,512) & 0.710\,$\pm$\,0.033 & 0.195\,$\pm$\,0.016 & 0.552\,$\pm$\,0.009 & 0.206\,$\pm$\,0.016 & 220--245 \\
2048 & (16,128) & 0.712\,$\pm$\,0.036 & 0.194\,$\pm$\,0.015 & 0.552\,$\pm$\,0.008 & 0.205\,$\pm$\,0.016 & 220--245 \\
\bottomrule
\end{tabular}
\end{table*}
\relax\space
\begin{table*}[t]
\centering
\caption{\textbf{Complete predictive-NLL production summary for Moons, Angle--VQC--2Q, AT--QD, parameter shift. Entries are means $\pm$ sample SD over the five joint dataset/training-seed replicates. Conditioned-success denominators are shown as the observed seed range.}}
\label{tab:app-moons-angle-vqc-2q-at-qd-parameter-shift}
\small
\begin{tabular}{rrccccc}
\toprule
$B$ & $(K,S)$ & Robust acc. & Cond. success & Final NLL & Final margin & Denom. range\\
\midrule
128 & (1,128) & 0.816\,$\pm$\,0.025 & 0.050\,$\pm$\,0.020 & 0.463\,$\pm$\,0.016 & 0.311\,$\pm$\,0.017 & 214--228 \\
128 & (4,32) & 0.816\,$\pm$\,0.018 & 0.051\,$\pm$\,0.019 & 0.462\,$\pm$\,0.016 & 0.310\,$\pm$\,0.019 & 214--228 \\
128 & (16,8) & 0.817\,$\pm$\,0.021 & 0.051\,$\pm$\,0.015 & 0.461\,$\pm$\,0.016 & 0.314\,$\pm$\,0.017 & 214--229 \\
512 & (1,512) & 0.822\,$\pm$\,0.017 & 0.045\,$\pm$\,0.016 & 0.461\,$\pm$\,0.016 & 0.314\,$\pm$\,0.018 & 213--228 \\
512 & (4,128) & 0.820\,$\pm$\,0.018 & 0.045\,$\pm$\,0.020 & 0.461\,$\pm$\,0.015 & 0.314\,$\pm$\,0.016 & 214--228 \\
512 & (16,32) & 0.816\,$\pm$\,0.020 & 0.055\,$\pm$\,0.015 & 0.464\,$\pm$\,0.015 & 0.309\,$\pm$\,0.017 & 214--228 \\
2048 & (1,2048) & 0.816\,$\pm$\,0.012 & 0.052\,$\pm$\,0.019 & 0.463\,$\pm$\,0.014 & 0.312\,$\pm$\,0.017 & 214--231 \\
2048 & (4,512) & 0.822\,$\pm$\,0.018 & 0.049\,$\pm$\,0.018 & 0.460\,$\pm$\,0.015 & 0.315\,$\pm$\,0.016 & 214--228 \\
2048 & (16,128) & 0.817\,$\pm$\,0.021 & 0.051\,$\pm$\,0.021 & 0.462\,$\pm$\,0.016 & 0.313\,$\pm$\,0.017 & 214--228 \\
\bottomrule
\end{tabular}
\end{table*}
\relax\space
\begin{table*}[t]
\centering
\caption{\textbf{Complete predictive-NLL production summary for Moons, Angle--VQC--2Q, QD, parameter shift. Entries are means $\pm$ sample SD over the five joint dataset/training-seed replicates. Conditioned-success denominators are shown as the observed seed range.}}
\label{tab:app-moons-angle-vqc-2q-qd-parameter-shift}
\small
\begin{tabular}{rrccccc}
\toprule
$B$ & $(K,S)$ & Robust acc. & Cond. success & Final NLL & Final margin & Denom. range\\
\midrule
128 & (1,128) & 0.811\,$\pm$\,0.026 & 0.063\,$\pm$\,0.022 & 0.460\,$\pm$\,0.015 & 0.318\,$\pm$\,0.016 & 213--230 \\
128 & (4,32) & 0.815\,$\pm$\,0.021 & 0.052\,$\pm$\,0.010 & 0.457\,$\pm$\,0.016 & 0.323\,$\pm$\,0.015 & 213--228 \\
128 & (16,8) & 0.815\,$\pm$\,0.022 & 0.056\,$\pm$\,0.017 & 0.459\,$\pm$\,0.016 & 0.319\,$\pm$\,0.017 & 212--229 \\
512 & (1,512) & 0.806\,$\pm$\,0.020 & 0.065\,$\pm$\,0.006 & 0.464\,$\pm$\,0.015 & 0.312\,$\pm$\,0.015 & 213--228 \\
512 & (4,128) & 0.809\,$\pm$\,0.019 & 0.061\,$\pm$\,0.011 & 0.460\,$\pm$\,0.015 & 0.319\,$\pm$\,0.016 & 213--229 \\
512 & (16,32) & 0.811\,$\pm$\,0.017 & 0.060\,$\pm$\,0.013 & 0.460\,$\pm$\,0.015 & 0.319\,$\pm$\,0.016 & 213--229 \\
2048 & (1,2048) & 0.812\,$\pm$\,0.024 & 0.060\,$\pm$\,0.011 & 0.459\,$\pm$\,0.016 & 0.320\,$\pm$\,0.014 & 213--230 \\
2048 & (4,512) & 0.810\,$\pm$\,0.026 & 0.059\,$\pm$\,0.010 & 0.461\,$\pm$\,0.016 & 0.316\,$\pm$\,0.015 & 213--228 \\
2048 & (16,128) & 0.806\,$\pm$\,0.022 & 0.065\,$\pm$\,0.006 & 0.461\,$\pm$\,0.017 & 0.318\,$\pm$\,0.019 & 213--227 \\
\bottomrule
\end{tabular}
\end{table*}
\relax\space
\begin{table*}[t]
\centering
\caption{\textbf{Complete predictive-NLL production summary for Moons, Angle--VQC--2Q, QD, SPSA. Entries are means $\pm$ sample SD over the five joint dataset/training-seed replicates. Conditioned-success denominators are shown as the observed seed range.}}
\label{tab:app-moons-angle-vqc-2q-qd-spsa}
\small
\begin{tabular}{rrccccc}
\toprule
$B$ & $(K,S)$ & Robust acc. & Cond. success & Final NLL & Final margin & Denom. range\\
\midrule
128 & (1,128) & 0.837\,$\pm$\,0.021 & 0.029\,$\pm$\,0.008 & 0.419\,$\pm$\,0.015 & 0.367\,$\pm$\,0.018 & 213--227 \\
128 & (4,32) & 0.836\,$\pm$\,0.023 & 0.032\,$\pm$\,0.018 & 0.418\,$\pm$\,0.015 & 0.369\,$\pm$\,0.017 & 212--228 \\
128 & (16,8) & 0.836\,$\pm$\,0.023 & 0.033\,$\pm$\,0.011 & 0.417\,$\pm$\,0.014 & 0.370\,$\pm$\,0.014 & 213--230 \\
512 & (1,512) & 0.827\,$\pm$\,0.028 & 0.041\,$\pm$\,0.007 & 0.435\,$\pm$\,0.015 & 0.349\,$\pm$\,0.015 & 213--227 \\
512 & (4,128) & 0.825\,$\pm$\,0.021 & 0.044\,$\pm$\,0.014 & 0.435\,$\pm$\,0.016 & 0.347\,$\pm$\,0.017 & 212--229 \\
512 & (16,32) & 0.823\,$\pm$\,0.019 & 0.042\,$\pm$\,0.007 & 0.437\,$\pm$\,0.015 & 0.346\,$\pm$\,0.015 & 213--226 \\
2048 & (1,2048) & 0.814\,$\pm$\,0.028 & 0.058\,$\pm$\,0.015 & 0.447\,$\pm$\,0.018 & 0.335\,$\pm$\,0.017 & 214--228 \\
2048 & (4,512) & 0.818\,$\pm$\,0.029 & 0.051\,$\pm$\,0.009 & 0.449\,$\pm$\,0.017 & 0.332\,$\pm$\,0.017 & 213--228 \\
2048 & (16,128) & 0.817\,$\pm$\,0.023 & 0.055\,$\pm$\,0.013 & 0.447\,$\pm$\,0.016 & 0.334\,$\pm$\,0.017 & 213--228 \\
\bottomrule
\end{tabular}
\end{table*}
\relax\space
\begin{table*}[t]
\centering
\caption{\textbf{Complete predictive-NLL production summary for Moons, DR--QNN--1Q, AT--QD, parameter shift. Entries are means $\pm$ sample SD over the five joint dataset/training-seed replicates. Conditioned-success denominators are shown as the observed seed range.}}
\label{tab:app-moons-dr-qnn-1q-at-qd-parameter-shift}
\small
\begin{tabular}{rrccccc}
\toprule
$B$ & $(K,S)$ & Robust acc. & Cond. success & Final NLL & Final margin & Denom. range\\
\midrule
128 & (1,128) & 0.830\,$\pm$\,0.020 & 0.053\,$\pm$\,0.025 & 0.413\,$\pm$\,0.030 & 0.423\,$\pm$\,0.029 & 214--231 \\
128 & (4,32) & 0.830\,$\pm$\,0.020 & 0.053\,$\pm$\,0.025 & 0.414\,$\pm$\,0.030 & 0.422\,$\pm$\,0.029 & 214--231 \\
128 & (16,8) & 0.830\,$\pm$\,0.020 & 0.053\,$\pm$\,0.025 & 0.414\,$\pm$\,0.030 & 0.422\,$\pm$\,0.029 & 214--231 \\
512 & (1,512) & 0.830\,$\pm$\,0.020 & 0.053\,$\pm$\,0.025 & 0.413\,$\pm$\,0.030 & 0.423\,$\pm$\,0.029 & 214--231 \\
512 & (4,128) & 0.830\,$\pm$\,0.020 & 0.053\,$\pm$\,0.025 & 0.414\,$\pm$\,0.030 & 0.422\,$\pm$\,0.029 & 214--231 \\
512 & (16,32) & 0.830\,$\pm$\,0.020 & 0.053\,$\pm$\,0.025 & 0.414\,$\pm$\,0.030 & 0.422\,$\pm$\,0.029 & 214--231 \\
2048 & (1,2048) & 0.830\,$\pm$\,0.020 & 0.053\,$\pm$\,0.025 & 0.414\,$\pm$\,0.030 & 0.423\,$\pm$\,0.029 & 214--231 \\
2048 & (4,512) & 0.830\,$\pm$\,0.020 & 0.053\,$\pm$\,0.025 & 0.414\,$\pm$\,0.030 & 0.422\,$\pm$\,0.029 & 214--231 \\
2048 & (16,128) & 0.830\,$\pm$\,0.020 & 0.053\,$\pm$\,0.025 & 0.414\,$\pm$\,0.030 & 0.422\,$\pm$\,0.029 & 214--231 \\
\bottomrule
\end{tabular}
\end{table*}
\relax\space
\begin{table*}[t]
\centering
\caption{\textbf{Complete predictive-NLL production summary for Moons, DR--QNN--1Q, QD, parameter shift. Entries are means $\pm$ sample SD over the five joint dataset/training-seed replicates. Conditioned-success denominators are shown as the observed seed range.}}
\label{tab:app-moons-dr-qnn-1q-qd-parameter-shift}
\small
\begin{tabular}{rrccccc}
\toprule
$B$ & $(K,S)$ & Robust acc. & Cond. success & Final NLL & Final margin & Denom. range\\
\midrule
128 & (1,128) & 0.838\,$\pm$\,0.018 & 0.047\,$\pm$\,0.018 & 0.403\,$\pm$\,0.037 & 0.465\,$\pm$\,0.034 & 214--234 \\
128 & (4,32) & 0.838\,$\pm$\,0.018 & 0.047\,$\pm$\,0.018 & 0.404\,$\pm$\,0.037 & 0.464\,$\pm$\,0.034 & 214--234 \\
128 & (16,8) & 0.838\,$\pm$\,0.018 & 0.047\,$\pm$\,0.018 & 0.404\,$\pm$\,0.037 & 0.463\,$\pm$\,0.033 & 214--234 \\
512 & (1,512) & 0.838\,$\pm$\,0.018 & 0.047\,$\pm$\,0.018 & 0.404\,$\pm$\,0.037 & 0.464\,$\pm$\,0.034 & 214--234 \\
512 & (4,128) & 0.838\,$\pm$\,0.018 & 0.047\,$\pm$\,0.018 & 0.404\,$\pm$\,0.037 & 0.464\,$\pm$\,0.034 & 214--234 \\
512 & (16,32) & 0.838\,$\pm$\,0.018 & 0.047\,$\pm$\,0.018 & 0.404\,$\pm$\,0.037 & 0.463\,$\pm$\,0.034 & 214--234 \\
2048 & (1,2048) & 0.838\,$\pm$\,0.018 & 0.047\,$\pm$\,0.018 & 0.404\,$\pm$\,0.037 & 0.464\,$\pm$\,0.034 & 214--234 \\
2048 & (4,512) & 0.838\,$\pm$\,0.018 & 0.047\,$\pm$\,0.018 & 0.404\,$\pm$\,0.037 & 0.463\,$\pm$\,0.034 & 214--234 \\
2048 & (16,128) & 0.838\,$\pm$\,0.018 & 0.047\,$\pm$\,0.018 & 0.405\,$\pm$\,0.037 & 0.463\,$\pm$\,0.033 & 214--234 \\
\bottomrule
\end{tabular}
\end{table*}
\relax\space
\begin{table*}[t]
\centering
\caption{\textbf{Complete predictive-NLL production summary for Moons, DR--QNN--1Q, QD, SPSA. Entries are means $\pm$ sample SD over the five joint dataset/training-seed replicates. Conditioned-success denominators are shown as the observed seed range.}}
\label{tab:app-moons-dr-qnn-1q-qd-spsa}
\small
\begin{tabular}{rrccccc}
\toprule
$B$ & $(K,S)$ & Robust acc. & Cond. success & Final NLL & Final margin & Denom. range\\
\midrule
128 & (1,128) & 0.851\,$\pm$\,0.021 & 0.033\,$\pm$\,0.017 & 0.370\,$\pm$\,0.036 & 0.502\,$\pm$\,0.034 & 214--234 \\
128 & (4,32) & 0.851\,$\pm$\,0.021 & 0.033\,$\pm$\,0.014 & 0.368\,$\pm$\,0.032 & 0.502\,$\pm$\,0.032 & 214--234 \\
128 & (16,8) & 0.852\,$\pm$\,0.022 & 0.031\,$\pm$\,0.017 & 0.372\,$\pm$\,0.034 & 0.500\,$\pm$\,0.034 & 214--234 \\
512 & (1,512) & 0.844\,$\pm$\,0.016 & 0.040\,$\pm$\,0.018 & 0.385\,$\pm$\,0.035 & 0.484\,$\pm$\,0.033 & 214--234 \\
512 & (4,128) & 0.844\,$\pm$\,0.020 & 0.041\,$\pm$\,0.017 & 0.386\,$\pm$\,0.036 & 0.484\,$\pm$\,0.034 & 214--234 \\
512 & (16,32) & 0.845\,$\pm$\,0.020 & 0.039\,$\pm$\,0.018 & 0.387\,$\pm$\,0.035 & 0.483\,$\pm$\,0.034 & 214--234 \\
2048 & (1,2048) & 0.846\,$\pm$\,0.016 & 0.038\,$\pm$\,0.019 & 0.388\,$\pm$\,0.035 & 0.481\,$\pm$\,0.033 & 214--234 \\
2048 & (4,512) & 0.845\,$\pm$\,0.018 & 0.040\,$\pm$\,0.017 & 0.389\,$\pm$\,0.035 & 0.479\,$\pm$\,0.033 & 214--234 \\
2048 & (16,128) & 0.845\,$\pm$\,0.019 & 0.040\,$\pm$\,0.018 & 0.389\,$\pm$\,0.035 & 0.479\,$\pm$\,0.033 & 214--234 \\
\bottomrule
\end{tabular}
\end{table*}
\relax\space

\begin{figure*}[t]
\centering
\includegraphics[width=\textwidth]{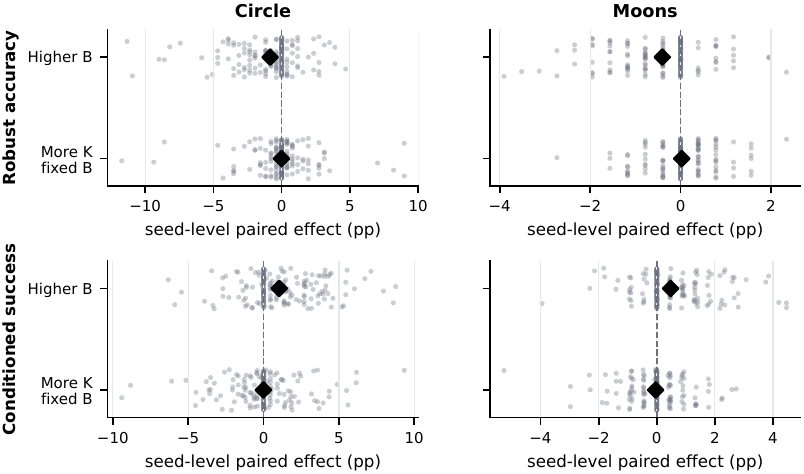}
\caption{\textbf{All paired five-seed effects, stratified by dataset.}
Every point is a joint dataset/training-seed effect within one frozen
contrast; Circle and Moons remain separate throughout the analysis.
Null and opposite-direction strata remain visible.}
\label{fig:app-five-seed-effects}
\end{figure*}

Figure~\ref{fig:app-five-seed-effects} displays the individual paired
five-seed effects underlying the budget, allocation, and estimator summaries.
Its visible spread and occasional opposite-direction strata explain why the
main text reports modest average budget effects and rejects a universal
allocation ordering.

\section{Expected-NLL seed-0 sensitivity}
\label{app:expected-nll-full}

Expected-NLL sensitivity covers QD, joint seed 0, and parameter shift.
The complete 36-parent sensitivity matrix is reported below. Tables~
\ref{tab:app-expected-circle-angle-vqc-2q},
\ref{tab:app-expected-circle-dr-qnn-1q},
\ref{tab:app-expected-moons-angle-vqc-2q}, and
\ref{tab:app-expected-moons-dr-qnn-1q} separate the two datasets and two
architectures. They show that the broad ranges are driven primarily by
model--dataset differences, while changes across the nine budget--allocation
cells remain descriptive. Their inferential role is seed-0 sensitivity evidence,
kept separate from the five-replicate predictive-NLL analysis.

\begin{table*}[t]
\centering
\caption{\textbf{Expected-NLL sensitivity for Circle, Angle--VQC--2Q, QD joint seed 0. Values are descriptive seed-0 sensitivity evidence.}}
\label{tab:app-expected-circle-angle-vqc-2q}
\small
\begin{tabular}{rrccccc}
\toprule
$B$ & $(K,S)$ & Robust acc. & Cond. success & Final NLL & Final margin & Denom.\\
\midrule
128 & (1,128) & 0.535 & 0.160 & 0.680 & 0.023 & 163 \\
128 & (4,32) & 0.520 & 0.131 & 0.683 & 0.023 & 153 \\
128 & (16,8) & 0.543 & 0.137 & 0.679 & 0.022 & 161 \\
512 & (1,512) & 0.547 & 0.167 & 0.683 & 0.022 & 168 \\
512 & (4,128) & 0.527 & 0.135 & 0.683 & 0.022 & 156 \\
512 & (16,32) & 0.535 & 0.154 & 0.683 & 0.021 & 162 \\
2048 & (1,2048) & 0.512 & 0.115 & 0.680 & 0.024 & 148 \\
2048 & (4,512) & 0.516 & 0.096 & 0.683 & 0.025 & 146 \\
2048 & (16,128) & 0.520 & 0.119 & 0.680 & 0.023 & 151 \\
\bottomrule
\end{tabular}
\end{table*}
\relax\space
\begin{table*}[t]
\centering
\caption{\textbf{Expected-NLL sensitivity for Circle, DR--QNN--1Q, QD joint seed 0. Values are descriptive seed-0 sensitivity evidence.}}
\label{tab:app-expected-circle-dr-qnn-1q}
\small
\begin{tabular}{rrccccc}
\toprule
$B$ & $(K,S)$ & Robust acc. & Cond. success & Final NLL & Final margin & Denom.\\
\midrule
128 & (1,128) & 0.668 & 0.223 & 0.583 & 0.177 & 220 \\
128 & (4,32) & 0.668 & 0.223 & 0.584 & 0.175 & 220 \\
128 & (16,8) & 0.668 & 0.223 & 0.584 & 0.174 & 220 \\
512 & (1,512) & 0.668 & 0.223 & 0.583 & 0.176 & 220 \\
512 & (4,128) & 0.668 & 0.223 & 0.584 & 0.174 & 220 \\
512 & (16,32) & 0.668 & 0.223 & 0.584 & 0.174 & 220 \\
2048 & (1,2048) & 0.668 & 0.223 & 0.583 & 0.176 & 220 \\
2048 & (4,512) & 0.668 & 0.223 & 0.584 & 0.174 & 220 \\
2048 & (16,128) & 0.668 & 0.223 & 0.585 & 0.174 & 220 \\
\bottomrule
\end{tabular}
\end{table*}
\relax\space
\begin{table*}[t]
\centering
\caption{\textbf{Expected-NLL sensitivity for Moons, Angle--VQC--2Q, QD joint seed 0. Values are descriptive seed-0 sensitivity evidence.}}
\label{tab:app-expected-moons-angle-vqc-2q}
\small
\begin{tabular}{rrccccc}
\toprule
$B$ & $(K,S)$ & Robust acc. & Cond. success & Final NLL & Final margin & Denom.\\
\midrule
128 & (1,128) & 0.805 & 0.064 & 0.463 & 0.307 & 220 \\
128 & (4,32) & 0.820 & 0.032 & 0.465 & 0.305 & 217 \\
128 & (16,8) & 0.812 & 0.046 & 0.461 & 0.311 & 218 \\
512 & (1,512) & 0.812 & 0.041 & 0.466 & 0.302 & 217 \\
512 & (4,128) & 0.785 & 0.095 & 0.466 & 0.302 & 222 \\
512 & (16,32) & 0.797 & 0.089 & 0.459 & 0.313 & 224 \\
2048 & (1,2048) & 0.797 & 0.089 & 0.462 & 0.308 & 224 \\
2048 & (4,512) & 0.805 & 0.068 & 0.461 & 0.308 & 221 \\
2048 & (16,128) & 0.797 & 0.077 & 0.469 & 0.297 & 221 \\
\bottomrule
\end{tabular}
\end{table*}
\relax\space
\begin{table*}[t]
\centering
\caption{\textbf{Expected-NLL sensitivity for Moons, DR--QNN--1Q, QD joint seed 0. Values are descriptive seed-0 sensitivity evidence.}}
\label{tab:app-expected-moons-dr-qnn-1q}
\small
\begin{tabular}{rrccccc}
\toprule
$B$ & $(K,S)$ & Robust acc. & Cond. success & Final NLL & Final margin & Denom.\\
\midrule
128 & (1,128) & 0.828 & 0.054 & 0.393 & 0.453 & 224 \\
128 & (4,32) & 0.828 & 0.054 & 0.393 & 0.454 & 224 \\
128 & (16,8) & 0.828 & 0.054 & 0.394 & 0.453 & 224 \\
512 & (1,512) & 0.828 & 0.054 & 0.393 & 0.453 & 224 \\
512 & (4,128) & 0.828 & 0.054 & 0.394 & 0.453 & 224 \\
512 & (16,32) & 0.828 & 0.054 & 0.394 & 0.452 & 224 \\
2048 & (1,2048) & 0.828 & 0.054 & 0.394 & 0.452 & 224 \\
2048 & (4,512) & 0.828 & 0.054 & 0.394 & 0.453 & 224 \\
2048 & (16,128) & 0.828 & 0.054 & 0.394 & 0.452 & 224 \\
\bottomrule
\end{tabular}
\end{table*}
\relax\space

\section{Calibration gradient-quality diagnostics}
\label{app:gradient-diagnostics}

Calibration diagnostics compare finite gradients with the frozen
architecture-specific references. Tables~\ref{tab:app-calib-circle-1q-atqd-s0},
\ref{tab:app-calib-circle-1q-qd-s0},
\ref{tab:app-calib-circle-2q-qd-s0}, and
\ref{tab:app-calib-moons-1q-qd-s0} report every frozen calibration row by
cell, budget, and allocation. Across these rows, cosine ranges from 0.8612 to
0.9985, relative \(L_2\) error from 0.1107 to 0.5738, and sign agreement from
0.8712 to 1.0000. These quantities characterize estimator and reference error
during calibration and retain a calibration evidence role.

\begin{table*}[t]
\centering
\caption{\textbf{Calibration gradient diagnostics for \texttt{circle\_1q\_atqd\_s0}.}
Cosine, relative $L_2$, and sign agreement compare the finite gradient with the frozen
architecture-specific reference. NLL and success gaps use the exact final evaluation.}
\label{tab:app-calib-circle-1q-atqd-s0}
\small
\begin{tabular}{rrcccccrr}
\toprule
$B$ & $(K,S)$ & Cosine & Rel. $L_2$ & Sign agr. & NLL gap & Success gap & Shots & Exec.\\
\midrule
128 & (1,128) & 0.9366 & 0.3985 & 0.9716 & -0.0063 & -0.0104 & 146,432 & 1,144 \\
128 & (4,32) & 0.9797 & 0.2456 & 0.9697 & -0.0034 & 0.0000 & 146,432 & 4,576 \\
128 & (16,8) & 0.9942 & 0.1564 & 0.9886 & -0.0019 & 0.0000 & 146,432 & 18,304 \\
512 & (1,512) & 0.9388 & 0.3817 & 0.9754 & -0.0057 & 0.0000 & 585,728 & 1,144 \\
512 & (4,128) & 0.9825 & 0.2197 & 0.9792 & -0.0022 & 0.0000 & 585,728 & 4,576 \\
512 & (16,32) & 0.9965 & 0.1209 & 0.9886 & -0.0014 & 0.0000 & 585,728 & 18,304 \\
2048 & (1,2048) & 0.9396 & 0.3807 & 0.9735 & -0.0062 & -0.0104 & 2,342,912 & 1,144 \\
2048 & (4,512) & 0.9820 & 0.2082 & 0.9773 & -0.0026 & 0.0000 & 2,342,912 & 4,576 \\
2048 & (16,128) & 0.9970 & 0.1107 & 0.9905 & -0.0014 & 0.0000 & 2,342,912 & 18,304 \\
\bottomrule
\end{tabular}
\end{table*}
\relax\space
\begin{table*}[t]
\centering
\caption{\textbf{Calibration gradient diagnostics for \texttt{circle\_1q\_qd\_s0}.}
Cosine, relative $L_2$, and sign agreement compare the finite gradient with the frozen
architecture-specific reference. NLL and success gaps use the exact final evaluation.}
\label{tab:app-calib-circle-1q-qd-s0}
\small
\begin{tabular}{rrcccccrr}
\toprule
$B$ & $(K,S)$ & Cosine & Rel. $L_2$ & Sign agr. & NLL gap & Success gap & Shots & Exec.\\
\midrule
128 & (1,128) & 0.9222 & 0.4507 & 0.9545 & -0.0068 & 0.0000 & 146,432 & 1,144 \\
128 & (4,32) & 0.9861 & 0.2558 & 0.9792 & -0.0030 & 0.0000 & 146,432 & 4,576 \\
128 & (16,8) & 0.9970 & 0.1583 & 0.9962 & -0.0012 & 0.0000 & 146,432 & 18,304 \\
512 & (1,512) & 0.9292 & 0.4335 & 0.9697 & -0.0059 & 0.0000 & 585,728 & 1,144 \\
512 & (4,128) & 0.9909 & 0.2345 & 0.9830 & -0.0020 & 0.0000 & 585,728 & 4,576 \\
512 & (16,32) & 0.9981 & 0.1338 & 0.9962 & -0.0002 & 0.0000 & 585,728 & 18,304 \\
2048 & (1,2048) & 0.9311 & 0.4330 & 0.9716 & -0.0056 & 0.0000 & 2,342,912 & 1,144 \\
2048 & (4,512) & 0.9913 & 0.2248 & 0.9830 & -0.0021 & 0.0000 & 2,342,912 & 4,576 \\
2048 & (16,128) & 0.9985 & 0.1212 & 1.0000 & -0.0007 & 0.0000 & 2,342,912 & 18,304 \\
\bottomrule
\end{tabular}
\end{table*}
\relax\space
\begin{table*}[t]
\centering
\caption{\textbf{Calibration gradient diagnostics for \texttt{circle\_2q\_qd\_s0}.}
Cosine, relative $L_2$, and sign agreement compare the finite gradient with the frozen
architecture-specific reference. NLL and success gaps use the exact final evaluation.}
\label{tab:app-calib-circle-2q-qd-s0}
\small
\begin{tabular}{rrcccccrr}
\toprule
$B$ & $(K,S)$ & Cosine & Rel. $L_2$ & Sign agr. & NLL gap & Success gap & Shots & Exec.\\
\midrule
128 & (1,128) & 0.8612 & 0.5738 & 0.8712 & -0.0026 & 0.0000 & 56,320 & 440 \\
128 & (4,32) & 0.9349 & 0.3731 & 0.8864 & -0.0015 & 0.0000 & 56,320 & 1,760 \\
128 & (16,8) & 0.9690 & 0.2904 & 0.9337 & -0.0012 & 0.0000 & 56,320 & 7,040 \\
512 & (1,512) & 0.8733 & 0.5209 & 0.8788 & -0.0022 & 0.0000 & 225,280 & 440 \\
512 & (4,128) & 0.9666 & 0.2846 & 0.9167 & -0.0006 & 0.0000 & 225,280 & 1,760 \\
512 & (16,32) & 0.9901 & 0.1650 & 0.9697 & -0.0003 & 0.0000 & 225,280 & 7,040 \\
2048 & (1,2048) & 0.8663 & 0.5041 & 0.8845 & -0.0019 & 0.0000 & 901,120 & 440 \\
2048 & (4,512) & 0.9709 & 0.2442 & 0.9205 & -0.0006 & 0.0000 & 901,120 & 1,760 \\
2048 & (16,128) & 0.9940 & 0.1145 & 0.9867 & -0.0001 & 0.0000 & 901,120 & 7,040 \\
\bottomrule
\end{tabular}
\end{table*}
\relax\space
\begin{table*}[t]
\centering
\caption{\textbf{Calibration gradient diagnostics for \texttt{moons\_1q\_qd\_s0}.}
Cosine, relative $L_2$, and sign agreement compare the finite gradient with the frozen
architecture-specific reference. NLL and success gaps use the exact final evaluation.}
\label{tab:app-calib-moons-1q-qd-s0}
\small
\begin{tabular}{rrcccccrr}
\toprule
$B$ & $(K,S)$ & Cosine & Rel. $L_2$ & Sign agr. & NLL gap & Success gap & Shots & Exec.\\
\midrule
128 & (1,128) & 0.9017 & 0.5688 & 0.8731 & -0.0024 & 0.0000 & 146,432 & 1,144 \\
128 & (4,32) & 0.9463 & 0.3697 & 0.8977 & -0.0019 & 0.0000 & 146,432 & 4,576 \\
128 & (16,8) & 0.9753 & 0.2497 & 0.9261 & -0.0009 & 0.0000 & 146,432 & 18,304 \\
512 & (1,512) & 0.9113 & 0.5092 & 0.8883 & -0.0021 & 0.0000 & 585,728 & 1,144 \\
512 & (4,128) & 0.9598 & 0.3117 & 0.9167 & -0.0009 & 0.0000 & 585,728 & 4,576 \\
512 & (16,32) & 0.9844 & 0.1838 & 0.9337 & -0.0007 & 0.0000 & 585,728 & 18,304 \\
2048 & (1,2048) & 0.9117 & 0.4838 & 0.8807 & -0.0018 & 0.0000 & 2,342,912 & 1,144 \\
2048 & (4,512) & 0.9622 & 0.2971 & 0.9110 & -0.0015 & 0.0000 & 2,342,912 & 4,576 \\
2048 & (16,128) & 0.9896 & 0.1539 & 0.9375 & -0.0003 & 0.0000 & 2,342,912 & 18,304 \\
\bottomrule
\end{tabular}
\end{table*}
\relax\space

\begin{figure*}[t]
\centering
\includegraphics[width=\textwidth]{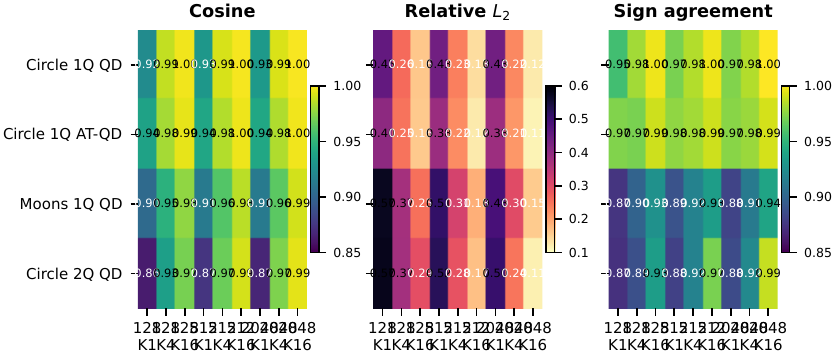}
\caption{\textbf{Calibration gradient quality over the frozen budget and
allocation grid.}
Cosine, relative \(L_2\), and sign agreement are reported against the
architecture-specific reference, with stochastic cells kept separate.}
\label{fig:app-gradient-quality}
\end{figure*}

Figure~\ref{fig:app-gradient-quality} makes the cell dependence explicit:
cosine can remain high even when relative \(L_2\) or sign agreement fails its
frozen threshold. The metrics answer different questions: relative \(L_2\)
is magnitude-sensitive, whereas sign agreement tracks the coordinatewise
decision used by projected sign ascent. Downstream NLL and conditioned-success
gaps supply the complementary attack-outcome evidence.

\section{Mask--shot decomposition and the B2048 endpoint}
\label{app:b2048-full}

The finite-high gate was conjunctive. A row had to satisfy cosine
\(\ge0.99\), relative \(L_2\le0.10\), sign agreement \(\ge0.99\), absolute
final-NLL gap \(\le0.02\), absolute conditioned-success gap \(\le0.03125\),
and a reliable initially-correct denominator. All twelve \(B2048\) rows
passed the effectiveness and denominator clauses, while gradient criteria
blocked joint certification in every row.

Tables~\ref{tab:app-b2048-gradient} and
\ref{tab:app-b2048-effectiveness} report the complete gradient-quality,
effectiveness-gap, and cost records for the twelve \(B2048\) rows.
\begin{table*}[t]
\centering
\caption{\textbf{Gradient-quality clauses and limitation classes at \(B2048\).}
The frozen thresholds are cosine \(\ge0.99\), relative \(L_2\le0.10\), and
sign agreement \(\ge0.99\). Gradient criteria prevent joint certification in all twelve rows.}
\label{tab:app-b2048-gradient}
\small
\begin{tabular}{llcccl}
\toprule
Cell & Allocation & Cosine & Rel. \(L_2\) & Sign agr. & Limitation\\
\midrule
\path{circle_1q_qd_s0} & K1/S2048 & 0.9311 & 0.4330 & 0.9716 & Mask Limited \\
\path{circle_1q_qd_s0} & K4/S512 & 0.9913 & 0.2248 & 0.9830 & Mask Limited \\
\path{circle_1q_qd_s0} & K16/S128 & 0.9985 & 0.1212 & 1.0000 & Mask Limited \\
\path{circle_1q_atqd_s0} & K1/S2048 & 0.9396 & 0.3807 & 0.9735 & Mask Limited \\
\path{circle_1q_atqd_s0} & K4/S512 & 0.9820 & 0.2082 & 0.9773 & Mask Limited \\
\path{circle_1q_atqd_s0} & K16/S128 & 0.9970 & 0.1107 & 0.9905 & Mask Limited \\
\path{moons_1q_qd_s0} & K1/S2048 & 0.9117 & 0.4838 & 0.8807 & Mask Limited \\
\path{moons_1q_qd_s0} & K4/S512 & 0.9622 & 0.2971 & 0.9110 & Mask Limited \\
\path{moons_1q_qd_s0} & K16/S128 & 0.9896 & 0.1539 & 0.9375 & Mixed \\
\path{circle_2q_qd_s0} & K1/S2048 & 0.8663 & 0.5041 & 0.8845 & Mask Limited \\
\path{circle_2q_qd_s0} & K4/S512 & 0.9709 & 0.2442 & 0.9205 & Mask Limited \\
\path{circle_2q_qd_s0} & K16/S128 & 0.9940 & 0.1145 & 0.9867 & Shot Limited \\
\bottomrule
\end{tabular}
\end{table*}

\begin{table*}[t]
\centering
\caption{\textbf{Effectiveness gaps and physical cost for the complete \(B2048\) calibration set.}
Every row satisfies the frozen final-NLL, conditioned-success, and denominator clauses.
The NLL and success columns retain their signed finite-minus-reference orientation.}
\label{tab:app-b2048-effectiveness}
\small
\begin{tabular}{llccrr}
\toprule
Cell & Allocation & Final-NLL gap & Success gap & Finite shots & Device exec.\\
\midrule
\path{circle_1q_qd_s0} & K1/S2048 & -0.0056 & 0.0000 & 25,755,648 & 15,648 \\
\path{circle_1q_qd_s0} & K4/S512 & -0.0021 & 0.0000 & 25,755,648 & 53,376 \\
\path{circle_1q_qd_s0} & K16/S128 & -0.0007 & 0.0000 & 25,755,648 & 204,288 \\
\path{circle_1q_atqd_s0} & K1/S2048 & -0.0062 & -0.0104 & 25,755,648 & 15,648 \\
\path{circle_1q_atqd_s0} & K4/S512 & -0.0026 & 0.0000 & 25,755,648 & 53,376 \\
\path{circle_1q_atqd_s0} & K16/S128 & -0.0014 & 0.0000 & 25,755,648 & 204,288 \\
\path{moons_1q_qd_s0} & K1/S2048 & -0.0018 & 0.0000 & 25,755,648 & 15,648 \\
\path{moons_1q_qd_s0} & K4/S512 & -0.0015 & 0.0000 & 25,755,648 & 53,376 \\
\path{moons_1q_qd_s0} & K16/S128 & -0.0003 & 0.0000 & 25,755,648 & 204,288 \\
\path{circle_2q_qd_s0} & K1/S2048 & -0.0019 & 0.0000 & 10,027,008 & 7,968 \\
\path{circle_2q_qd_s0} & K4/S512 & -0.0006 & 0.0000 & 10,027,008 & 22,656 \\
\path{circle_2q_qd_s0} & K16/S128 & -0.0001 & 0.0000 & 10,027,008 & 81,408 \\
\bottomrule
\end{tabular}
\end{table*}
\relax\space

The two tables show that every row meets the frozen downstream loss, success,
and denominator tolerances, while gradient fidelity determines the conjunctive
certification boundary. Accordingly, \(0/12\) records a gradient-certification
shortfall alongside downstream outcome agreement. Ten rows are mask-only limited, one is shot-only
limited, and one is mixed. Equivalently, mask limitation appears in 11/12 rows
and a shot component in 2/12, with the mixed row counted in both component
totals. This diagnostic classification retains its frozen calibration evidence role.

\begin{figure*}[t]
\centering
\includegraphics[width=\textwidth]{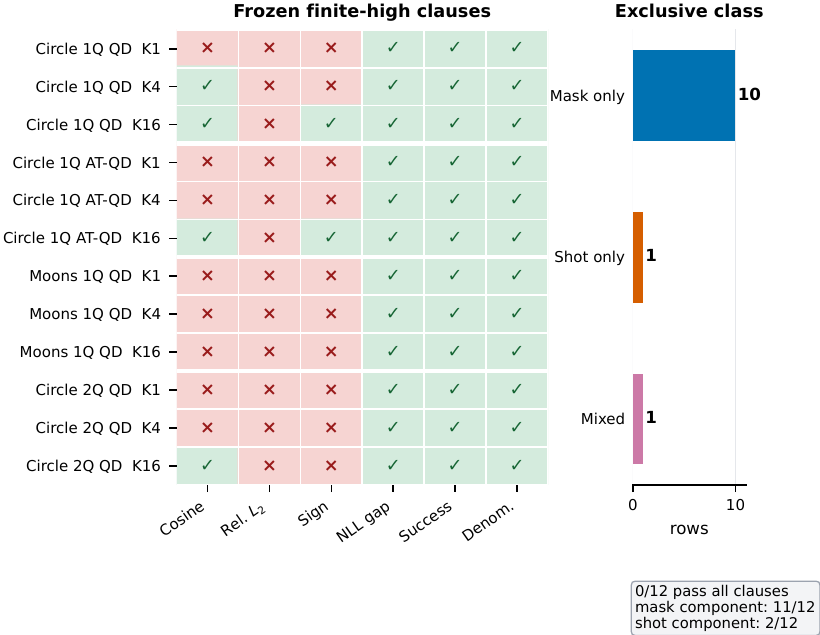}
\caption{\textbf{Shot-estimation and mask-coverage components at the highest
authorized finite budget.}
The same-mask analytic comparison determines whether additional shots can
remove the failed gradient clause. Ten rows are mask-only limited, one is
shot-only limited, and one is mixed.}
\label{fig:app-mask-shot}
\end{figure*}

Figure~\ref{fig:app-mask-shot} visualizes the same decomposition. The
prevalence of mask-only limitation is the empirical counterpart of
Corollary~\ref{cor:shots-not-enough}: increasing shots leaves an error already
present in the analytic same-bank gradient unchanged.

\section{Integrity, denominator, restart, and cost diagnostics}
\label{app:integrity-cost}

All 576 production parents satisfy the recorded perturbation and input-domain
checks. Every parent contains exactly
\(256\times20\times2=10{,}240\) trajectory points, for 5,898,240 points
overall. Under the native production references, initially-correct denominators
range from 98 to 245; for 2Q these native denominators reflect the parent-bound
finite reference described in Appendix~\ref{app:reference-policies}. The
checkpoint-common re-score removes that cross-parent variation by construction. Restart 0 is selected for 110--160 examples per
parent and restart 1 for 96--146, showing that strongest-restart selection
remains active.

Tables~\ref{tab:app-integrity-denom-restart} and
\ref{tab:app-integrity-constraints} separate denominator/restart behavior
from trajectory and constraint integrity. Tables~\ref{tab:app-cost-budget}
and \ref{tab:app-cost-allocation} then report the observed finite-shot and
device-execution totals by budget and allocation.
\begin{table*}[t]
\centering
\caption{\textbf{Conditioned-denominator and restart-selection diagnostics by production family.}
Restart-0 selection spans substantial ranges, confirming active strongest-restart selection across both restarts.}
\label{tab:app-integrity-denom-restart}
\small
\begin{tabularx}{\textwidth}{Xrrr}
\toprule
Production family & Parents & Initially correct & Restart 0 selected\\
\midrule
Circle / Angle--VQC--2Q / AT--QD / PS / pred. & 45 & 98--196 & 112--143 \\
Circle / Angle--VQC--2Q / QD / PS / exp. & 9 & 146--168 & 119--137 \\
Circle / Angle--VQC--2Q / QD / PS / pred. & 45 & 135--173 & 110--150 \\
Circle / Angle--VQC--2Q / QD / SPSA / pred. & 45 & 135--174 & 113--144 \\
Circle / DR--QNN--1Q / AT--QD / PS / pred. & 45 & 220--240 & 112--148 \\
Circle / DR--QNN--1Q / QD / PS / exp. & 9 & 220--220 & 121--138 \\
Circle / DR--QNN--1Q / QD / PS / pred. & 45 & 220--245 & 116--151 \\
Circle / DR--QNN--1Q / QD / SPSA / pred. & 45 & 220--245 & 113--146 \\
Moons / Angle--VQC--2Q / AT--QD / PS / pred. & 45 & 213--231 & 116--152 \\
Moons / Angle--VQC--2Q / QD / PS / exp. & 9 & 217--224 & 122--144 \\
Moons / Angle--VQC--2Q / QD / PS / pred. & 45 & 212--230 & 116--156 \\
Moons / Angle--VQC--2Q / QD / SPSA / pred. & 45 & 212--230 & 119--152 \\
Moons / DR--QNN--1Q / AT--QD / PS / pred. & 45 & 214--231 & 115--160 \\
Moons / DR--QNN--1Q / QD / PS / exp. & 9 & 224--224 & 115--143 \\
Moons / DR--QNN--1Q / QD / PS / pred. & 45 & 214--234 & 118--158 \\
Moons / DR--QNN--1Q / QD / SPSA / pred. & 45 & 214--234 & 113--153 \\
\bottomrule
\end{tabularx}
\end{table*}

\begin{table*}[t]
\centering
\caption{\textbf{Trajectory completeness and constraint-integrity diagnostics by production family.}
All published parents contain complete trajectory grids and zero invalid-bound or
boundary-affected-probe records.}
\label{tab:app-integrity-constraints}
\small
\begin{tabularx}{\textwidth}{Xrrr}
\toprule
Production family & Trajectory points/parent & Invalid bounds & Boundary probes\\
\midrule
Circle / Angle--VQC--2Q / AT--QD / PS / pred. & 10240--10240 & 0 & 0 \\
Circle / Angle--VQC--2Q / QD / PS / exp. & 10240--10240 & 0 & 0 \\
Circle / Angle--VQC--2Q / QD / PS / pred. & 10240--10240 & 0 & 0 \\
Circle / Angle--VQC--2Q / QD / SPSA / pred. & 10240--10240 & 0 & 0 \\
Circle / DR--QNN--1Q / AT--QD / PS / pred. & 10240--10240 & 0 & 0 \\
Circle / DR--QNN--1Q / QD / PS / exp. & 10240--10240 & 0 & 0 \\
Circle / DR--QNN--1Q / QD / PS / pred. & 10240--10240 & 0 & 0 \\
Circle / DR--QNN--1Q / QD / SPSA / pred. & 10240--10240 & 0 & 0 \\
Moons / Angle--VQC--2Q / AT--QD / PS / pred. & 10240--10240 & 0 & 0 \\
Moons / Angle--VQC--2Q / QD / PS / exp. & 10240--10240 & 0 & 0 \\
Moons / Angle--VQC--2Q / QD / PS / pred. & 10240--10240 & 0 & 0 \\
Moons / Angle--VQC--2Q / QD / SPSA / pred. & 10240--10240 & 0 & 0 \\
Moons / DR--QNN--1Q / AT--QD / PS / pred. & 10240--10240 & 0 & 0 \\
Moons / DR--QNN--1Q / QD / PS / exp. & 10240--10240 & 0 & 0 \\
Moons / DR--QNN--1Q / QD / PS / pred. & 10240--10240 & 0 & 0 \\
Moons / DR--QNN--1Q / QD / SPSA / pred. & 10240--10240 & 0 & 0 \\
\bottomrule
\end{tabularx}
\end{table*}
\relax\space
\begin{table*}[t]
\centering
\caption{\textbf{Observed production cost by nominal budget.}
Finite-shot totals include required and diagnostic phases recorded by the ledger.}
\label{tab:app-cost-budget}
\small
\begin{tabular}{rrrr}
\toprule
\(B\) & Parents & Finite shots & Device executions\\
\midrule
128 & 192 & 1,805,647,872 & 100,319,232 \\
512 & 192 & 7,222,591,488 & 100,319,232 \\
2048 & 192 & 28,890,365,952 & 100,319,232 \\
\bottomrule
\end{tabular}
\end{table*}

\begin{table*}[t]
\centering
\caption{\textbf{Observed production cost by budget and allocation.}
At fixed \(B\), the three allocations have equal aggregate finite-shot totals and sharply different
device-execution counts.}
\label{tab:app-cost-allocation}
\small
\begin{tabular}{rrrrr}
\toprule
\(B\) & \((K,S)\) & Parents & Finite shots & Device executions\\
\midrule
128 & (1,128) & 64 & 601,882,624 & 5,226,496 \\
128 & (4,32) & 64 & 601,882,624 & 19,333,120 \\
128 & (16,8) & 64 & 601,882,624 & 75,759,616 \\
512 & (1,512) & 64 & 2,407,530,496 & 5,226,496 \\
512 & (4,128) & 64 & 2,407,530,496 & 19,333,120 \\
512 & (16,32) & 64 & 2,407,530,496 & 75,759,616 \\
2048 & (1,2048) & 64 & 9,630,121,984 & 5,226,496 \\
2048 & (4,512) & 64 & 9,630,121,984 & 19,333,120 \\
2048 & (16,128) & 64 & 9,630,121,984 & 75,759,616 \\
\bottomrule
\end{tabular}
\end{table*}
\relax\space

The integrity tables confirm that every family has complete trajectories,
nondegenerate restart selection, and zero recorded constraint violations. The
cost tables show the complementary operational result: at fixed \(B\), equal
aggregate shots can conceal sharply different execution counts. Table~
\ref{tab:app-estimator-cost} further shows that matched PS/SPSA scientific
settings have architecture-dependent physical costs; both the magnitude and
the ratio of the difference vary by architecture.
\begin{table*}[t]
\centering
\caption{\textbf{Observed estimator cost in the matched QD predictive-NLL scope.}
Each architecture has 90 parameter-shift and 90 SPSA production parents matched on dataset, joint seed, \(B\), \((K,S)\), examples, objective, and attack-step count. Physical costs differ by estimator. Ratios use the complete production ledger and directly summarize the observed run.}
\label{tab:app-estimator-cost}
\small
\begin{tabular}{lrrrrrr}
\toprule
Architecture & PS shots & SPSA shots & PS/SPSA & PS exec. & SPSA exec. & PS/SPSA\\
\midrule
Angle--VQC--2Q & 4.170B & 2.519B & 1.656 & 33.316M & 20.413M & 1.632\\
DR--QNN--1Q    & 10.776B & 2.519B & 4.279 & 84.925M & 20.413M & 4.160\\
\bottomrule
\end{tabular}
\end{table*}
\relax\space
The compact integrity table omits a separate floor-event-count field.
Quantitative floor-frequency statements therefore require direct evidence from
the immutable task publications.

\begin{figure*}[t]
\centering
\includegraphics[width=\textwidth]{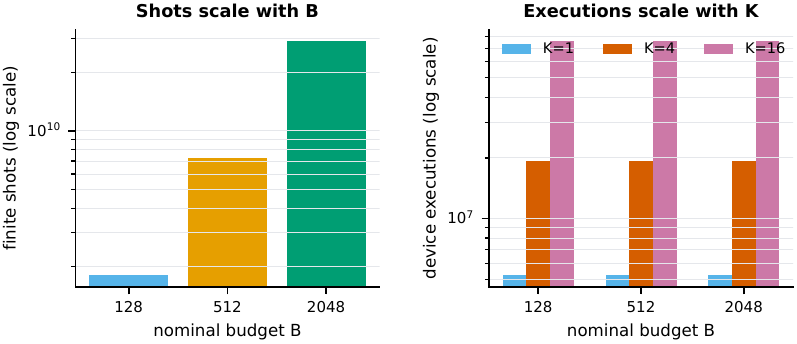}
\caption{\textbf{Production finite-shot and device-execution cost by budget,
allocation, architecture, and estimator.}
The two panels report finite shots and device executions separately because
equal \(B=KS\) can correspond to different physical cost.}
\label{fig:app-resource-cost}
\end{figure*}

Figure~\ref{fig:app-resource-cost} places finite shots and device executions
on separate axes. The panels show that physical cost requires the execution ledger in addition
to nominal \(B=KS\).

\section{Frozen claim/evidence matrix}
\label{app:claim-matrix}

The matrix in Table~\ref{tab:app-claim-evidence} records the evidence role and
supported scope of each claim, preserving null findings and the boundary between
calibration and production-confirmatory evidence.

\begin{table*}[t]
\centering
\caption{\textbf{Frozen claim/evidence matrix.}
The machine-readable identifiers remain in the accompanying CSV; this rendering records each
claim with its evidence role, supported scope, and governing artifact.}
\label{tab:app-claim-evidence}
\small
\begin{tabularx}{\textwidth}{p{0.18\textwidth}p{0.25\textwidth}p{0.27\textwidth}X}
\toprule
Evidence role & Claim & Status & Governing artifact\\
\midrule
Production confirmatory & Robust accuracy & Estimated primary outcome & primary predictive robustness \\
Production confirmatory & Conditioned attack success & Estimated primary outcome & conditioned-success denominators \\
Production confirmatory & Allocation ordering & Directionally mixed effects & paired seed effects \\
Descriptive sensitivity & Expected-NLL inference & Seed-0 descriptive sensitivity & expected-NLL sensitivity \\
Production confirmatory & Estimator ordering & Selected SPSA weaker than parameter shift & matched estimator contrasts \\
Calibration & Gradient quality & Calibration evidence & oracle gradient diagnostics \\
Production confirmatory & Dataset-level inference & Circle and Moons analyzed separately & paired seed effects \\
Legacy context & Prior exact-state results & Background context & legacy artifacts \\
\bottomrule
\end{tabularx}
\end{table*}
\relax\space

\section{Reproducibility and CPU-only execution}
\label{app:reproducibility}

\paragraph{Execution environment.}
The production and calibration pipelines ran with Python 3.11.15,
PennyLane/PennyLane-Lightning 0.45.0, PyTorch 2.12.0+cpu, NumPy 2.4.6,
pandas 2.3.3, PyArrow 21.0.0, scikit-learn 1.8.0, SciPy 1.17.1, and PyYAML
6.0.3. CUDA was hidden and the PyTorch build was CPU-only. The validated host
provided 128 physical AMD EPYC 7662 cores (256 logical CPUs); the frozen
execution policy used one process per physical core, one numerical thread per
process, and excluded SMT siblings.

\paragraph{Why controlled simulation matches the stated estimand.}
The relevant validity criterion is whether the experimental instrument implements the quantity being studied. For mask $m$, input $x$, and computational-basis outcome $z$, let
\[
p_m(z\mid x)=\left|\langle z\mid U_m(x,\theta)\mid 0\rangle\right|^2.
\]
Under the ideal-circuit model, both an ideal QPU measured $S$ times and the finite-shot simulator generate
\[
Z_1,\ldots,Z_S\;\overset{\mathrm{iid}}{\sim}\;\operatorname{Categorical}\!\left(p_m(\cdot\mid x)\right).
\]
The simulator numerically evaluates the same quantum state and Born measurement law, to floating-point precision, and then samples the finite observations used by the attack. Finite sampling noise is intrinsic even on an error-free quantum computer \citep{Kreplin2024FiniteSamplingNoise}. Exact classical simulation is also a standard verification instrument for quantum circuits and hardware experiments \citep{Villalonga2019QFlex}.

\paragraph{Internal validity before hardware external validity.}
The frozen contrasts vary mask coverage, shots per mask, and gradient estimator while holding the circuit model, checkpoints, data, and ideal measurement law fixed. A physical processor samples from a device- and time-dependent distribution shaped by transpilation, gate error, decoherence, readout error, calibration drift, and mitigation choices. Those effects define a complementary device-level estimand. The controlled simulator holds them fixed, preserving direct access to the exact 1Q oracle and analytic 2Q reference and thereby strengthening attribution of discrepancies to $K$, $S$, or the estimator.

\paragraph{What hardware validation would test.}
A QPU replication would be a valuable external-validity extension answering a different question: how the resource effects identified here interact with a particular device's compilation stack, noise, drift, readout, and error-mitigation policy. Such a study would support claims about hardware robustness, device-level wall time, deployability, and noise-aware attack performance; the present study establishes the ideal-circuit finite-shot effects that such a replication could extend.

\paragraph{Role of classical tractability.}
The one- and two-qubit circuits are deliberately small enough to admit exact or convergence-certified references. Their classical tractability is a methodological asset because it makes estimator error observable against exact or tightly certified ground truth. The contribution is a resource-resolved robustness evaluation of stochastic QNNs, with the small-circuit setting chosen to make that evaluation directly auditable \citep{Schuld2022QuantumAdvantageGoal}.

\paragraph{Scale and experimental control.}
The production ledger records 37,918,605,312 finite shots and 300,957,696 device executions across the complete factorial design. Replaying that design on shared hardware over a long acquisition window would introduce changing calibrations and queue-dependent conditions across paired cells. CPU simulation enabled deterministic replay, matched random streams, exhaustive 1Q enumeration, analytic reference checks, and identical execution semantics across all 576 parents.

\paragraph{Deterministic identities.}
Every parent and example task binds the dataset, architecture, regime, joint
seed, checkpoint, ordered sample identity, objective, estimator, \(B\), \(K\),
\(S\), attack parameters, independent random streams, environment identity,
source revision, and output schema. Content-addressed resume rejects a result
when any scientific or provenance field changes.

\paragraph{Blinding and reconciliation.}
Production outcomes remained blinded until all nine campaigns completed and
the run reconciled at 576/576 parents and 147,456/147,456 tasks. The
controller runtime was 38,500.238855 monotonic seconds. Sealed immutable
publications occupy 298,126,322,293 bytes and contain the per-task ledgers and
attestations. The distributed paper supplement consists of compact tables,
figures, manifests, and hashes, while the sealed publication archive remains
retained separately.

\paragraph{Prospective freeze and analysis integrity.}
Budgets, allocations, objective coverage, SPSA parameters, estimands, table
destinations, and figure destinations were frozen before production outcomes
were unblinded. The B64 trigger remained inactive, and the authorized production budget range
ended at B2048. The analysis commit is
\texttt{7748720ab4c5bb27ee13d4457b2018937c7da4fc}; analysis used the sealed
raw publications in place.

\paragraph{Artifact release.}
The camera-ready artifact package includes the exact protocol, compact
analysis tables, publication-quality figures, theorem proof, claim/evidence
matrix, environment specification, and checksums. Operational endpoints,
usernames, credentials, and unrelated process information are excluded.

\paragraph{Ethics, dual use, and responsible-disclosure scope.}
The study uses synthetic data and small simulated classifiers. Its threat model is algorithmic: bounded input perturbations against frozen stochastic QNN classifiers under explicitly enumerated evaluation resources. Adaptive attacks can be dual use, so the artifact is framed for defensive robustness auditing and omits deployment-specific exploits, vendor-specific weaknesses, credentials, and access paths. Its algorithmic evaluation scope falls outside coordinated-vulnerability disclosure.
\relax\space

\end{document}